\documentclass{article} 
\usepackage{iclr2027_conference,times}

\usepackage{amsmath,amsfonts,bm}

\def\eqref#1{equation~\ref{#1}}

\def\1{\bm{1}}

\DeclareMathAlphabet{\mathsfit}{\encodingdefault}{\sfdefault}{m}{sl}
\SetMathAlphabet{\mathsfit}{bold}{\encodingdefault}{\sfdefault}{bx}{n}

\usepackage{xcolor}
\definecolor{citecolor}{RGB}{65,105,225}
\usepackage{amsmath,amssymb}
\usepackage{algorithm}
\usepackage{algorithmic}
\usepackage{graphicx}
\usepackage[
    pagebackref=true,
    breaklinks=true,
    colorlinks=true,
    citecolor=citecolor,
    linkcolor=red,
    urlcolor=blue,
    bookmarks=false
]{hyperref}

\usepackage{url}
\usepackage{booktabs,multirow}
\usepackage{xcolor}
\usepackage{array}
\usepackage{colortbl}
\usepackage{arydshln}

\definecolor{PioneerBest}{HTML}{DDC9FA}
\definecolor{PioneerSecond}{HTML}{ECE9FC}

\newcommand{\pioneerbest}[1]{%
    \cellcolor{PioneerBest}\textbf{#1}}
\newcommand{\pioneersecond}[1]{%
    \cellcolor{PioneerSecond}#1}

\title{PIONEER: Panoramic Imagined Occupancy-guided Active Mapping for Efficient Aerial \\ Exploration}

\author{%
  Yilin Zhao$^{1}$%
  \thanks{Equal contribution. $^{\dagger}$Corresponding authors.}\kern0.45em,
  Zeyi Ren$^{1\ast\dagger}$, Wei Zuo$^{2}$, Jiawen Zhang$^{1}$,\\
  \textbf{Chengyang Li}$^{2}$, \textbf{Shuai Wang}$^{3}$,
  \textbf{Sheng Zhou}$^{1\dagger}$, \textbf{Zhisheng Niu}$^{1}$\\
  $^{1}$Tsinghua University \quad $^{2}$The University of Hong Kong\\
  $^{3}$Shenzhen Institutes of Advanced Technology, Chinese Academy of Sciences
}

\iclrfinalcopy 
\begin{document}

\maketitle

\begin{figure}[H]
    \centering
    \includegraphics[width=\textwidth]{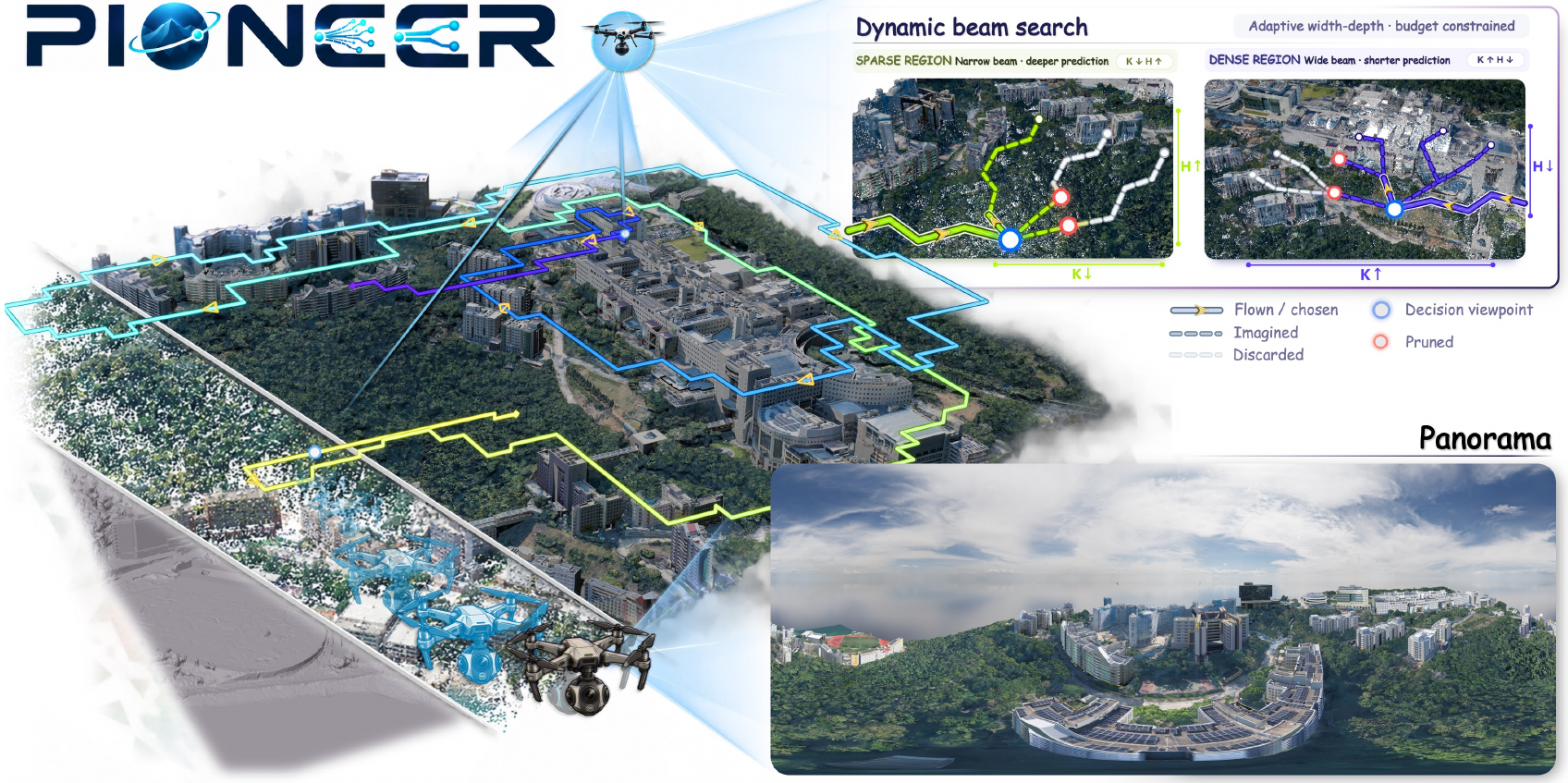}
    \caption{\textbf{Overview of PIONEER.}
    Near-complete panoramic coverage enables position-centric planning. The proposed method predicts unseen occupancy to estimate trajectory coverage gains and implements dynamic beam search to achieve more efficient aerial exploration.}\vspace{-0.1in}
    \label{fig:pioneer-overview}
\end{figure}

\begin{abstract}
Active mapping seeks informative observations for efficient aerial
exploration and reconstruction, yet perspective observations couple
viewpoint utility to camera positions and orientations, increasing
the cost of explicit search over candidate poses. Panoramic
vision instead provide nearly complete angular coverage and enable
position-centric planning. However, exploration in
large environments still requires anticipating occluded geometry
and allocating computation across candidate spatial trajectories.
We present \textbf{PIONEER}, a panoramic active mapping framework
for efficient large-scale aerial exploration. PIONEER integrates
panoramic evidence with a pretrained occupancy prior to estimate
cumulative coverage gain over future observation positions.
A learned scheduler adapts beam-search width and depth to the
mapping state, using predicted runtime and a prescribed planning
budget to select search configurations. We also construct a
metric-calibrated dataset from 3D assets derived from real-world
scenes, providing UE5-compatible textured environments and paired
perspective and $360^\circ\times180^\circ$ panoramic observations
for closed-loop evaluation.  Experiments demonstrate that PIONEER improves
coverage and reconstruction quality under matched exploration
time budgets. Dynamic search allocation further reduces the
time to reach a common coverage target.
\end{abstract}

\section{Introduction}

Aerial robots provide an efficient platform for exploring and reconstructing large environments, with applications in urban mapping, infrastructure inspection, and disaster response~\citep{he2021ground,silano2021power,tranzatto2022cerberus,xijie2026navdream}. The resulting map quality depends strongly on where observations are collected. Predefined flight paths cannot adapt to scene structures revealed during exploration and may therefore produce redundant observations or incomplete coverage. Active mapping addresses this problem by selecting informative observations online based on the current map~\citep{song2022view,tao2023seer,feng2023predrecon,zhang2025falcon}. 

However, most existing active mapping methods rely on perspective cameras and formulate viewpoint selection as a joint search over camera position and orientation~\citep{isler2016information,zhou2021fuel,li2026magician}. With a limited field of view, the value of an observation depends
on both camera position and viewing direction. Explicitly
enumerating these choices increases the number of candidate poses
evaluated during multi-step trajectory planning.

In contrast, panoramic cameras provide a natural way to reduce this search burden. A $360^\circ \times 180^\circ$ panoramic image provides nearly complete angular coverage at each location~\citep{lin2025panoramasurvey,jung2025im360,jin2026r3recon,chappidi2026opal}. The predicted observation value therefore depends mainly on the position rather than the camera heading. This allows viewpoint selection to be formulated as a position-centric search. Removing explicit orientation choices makes spatial trajectories the primary search variables. Existing researches have explored position-only planning under omnidirectional sensing and position sampling with separate orientation optimization~\citep{yoder2016autonomous,kompis2021informed}. However, these studies leave open how position-centric planning should be formulated and systematically evaluated for panoramic cameras in large-scale aerial explorations.

A central challenge in position-centric planning is predicting which surfaces occluded in the current panoramic view would become visible from future positions. Evaluating a large number of candidate trajectories also incurs substantial computational cost, while the benefit of additional search varies with scene structure and exploration progress. Therefore, effective exploration calls for both a spatial prior for unseen geometry and adaptive allocation of search effort. 

To address these challenges, we present \textbf{PIONEER},
a panoramic active mapping framework for efficient aerial
exploration in large environments. A pretrained occupancy prior
supplies hypotheses about unseen geometry for evaluating cumulative
coverage gain along candidate spatial trajectories. Beam width
controls the number of retained alternatives, while search depth
specifies the number of future translational decisions.
A learned scheduler selects both from the mapping state and the
available planning budget, using predicted runtime to identify
admissible configurations. This makes search effort responsive to
the current mapping state and its associated computational cost.

Evaluating this problem requires large environments that support closed-loop observation, planning, and reconstruction at metric scale. Representative panoramic datasets focus on indoor environments~\citep{zheng2020structured3d,armeni2017joint}, while large-scale outdoor datasets emphasize reconstruction and novel-view synthesis~\citep{li2023matrixcity,Turki_2022_CVPR}. This motivates an evaluation setting that combines panoramic observations with renderable, metric-calibrated scene assets for kilometer-scale aerial active mapping. We therefore construct a dataset using 3D assets derived from real-world scenes. It covers diverse coastal, campus, dense urban, and architectural environments. The dataset provides textured environments compatible with unreal engine, together with paired perspective and $360^\circ \times 180^\circ$ panoramic observations. Experiments show improved coverage and reconstruction quality
under matched exploration time budgets, with an additional
efficiency benefit from dynamic search allocation.

In summary, our contributions are threefold:
\begin{itemize}
    \item We formulate panoramic aerial active mapping as
    position-centric trajectory planning. Full spherical coverage
    removes explicit orientation enumeration from the ideal
    coverage objective, while an occupancy prior supports
    evaluation of future observation positions.

    \item We develop a learned beam-search scheduler that selects
    search width and depth from the mapping state and predicted
    runtime. It improves exploration efficiency over the evaluated
    fixed configuration by adapting search effort during mapping.

    \item We construct metric-calibrated outdoor environments with
    UE5-compatible textured meshes and paired perspective and
    panoramic observations for closed-loop evaluation.
    Experiments demonstrate improved coverage and reconstruction
    quality under matched exploration time budgets.
\end{itemize}

\section{Related Works}

\paragraph{Active Mapping.}
Active mapping selects informative observations to improve scene coverage and reconstruction. Classical methods guide exploration using frontiers or information gain~\citep{bircher2016receding,isler2016information}. Hierarchical planners such as FUEL~\citep{zhou2021fuel} and TARE~\citep{cao2021tare} improve scalability by separating local motion planning from global exploration. Recent learning-based methods estimate surface coverage or directly predict future viewpoints. SCONE~\citep{guedon2022scone} and MACARONS~\citep{guedon2023macarons} learn coverage priors, while GenNBV~\citep{chen2024gennbv} learns a generalizable viewpoint policy. NextBestPath~\citep{li2025nextbestpath} and MAGICIAN~\citep{li2026magician} further extend the planning horizon by predicting long-term goals or accumulated coverage gain. Nevertheless, most existing methods rely on perspective cameras and search over both camera position and orientation. This enlarges the action space and increases planning cost as the scene scale and search horizon grow. Our work studies position-centric panoramic exploration with adaptive allocation of spatial search effort based on predicted runtime and the mapping state.

\paragraph{Panoramic Vision.}
Panoramic cameras provide nearly complete angular coverage from each sensing position, reducing the dependence of observation quality on camera heading. A recent survey~\citep{lin2025panoramasurvey} reviews the transition from perspective to panoramic vision and identifies geometric distortion, nonuniform sampling, and boundary continuity as its main challenges. Panoramic observations have been applied to large indoor reconstruction in IM360~\citep{jung2025im360} and autonomous scan planning in Scanning Bot~\citep{lee2025scanningbot}. R3-RECON~\citep{jin2026r3recon} estimates omnidirectional view utility, while zero-shot active mapping~\citep{wang2026zeroshot} combines panoramic observations with bird's-eye-view representations. OPAL~\citep{chappidi2026opal} acquires omnidirectional context through deliberate yaw rotations for aerial exploration, but is evaluated in indoor environments. Recent work has extended panoramic perception to aerial settings. AirSim360~\citep{ge2026airsim360} provides a panoramic unmanned-aerial-vehicle (UAV) simulator and large-scale aerial observations. Fly360~\citep{zhang2026fly360} uses full-view perception for omnidirectional obstacle avoidance. PanoWorld~\citep{li2026panoworld} further introduces real-world panoramic UAV videos for controllable world generation. These studies motivate panoramic aerial perception; PIONEER
focuses on occupancy-guided spatial planning and adaptive search
allocation for active mapping in large environments.

\paragraph{Scene Representations for Active Mapping.}
Active mapping requires a scene representation that supports both online reconstruction and efficient evaluation of unexplored regions. Occupancy anticipation~\citep{ramakrishnan2020occupancy} predicts spatial structure beyond current observations, providing a useful prior for exploration. Neural radiance fields enable continuous reconstruction and uncertainty estimation, as demonstrated by Mega-NeRF~\citep{Turki_2022_CVPR} and NARUTO~\citep{feng2024naruto}, but their online optimization remains expensive. 3D Gaussian Splatting~\citep{kerbl2023gaussian} provides faster rendering and has been adopted by ActiveGS~\citep{jin2025activegs}, ActiveSplat~\citep{li2025activesplat}, ActiveGAMER~\citep{chen2025activegamer}, and GAVIS~\citep{xue2026gavis} for active reconstruction and uncertainty estimation. PanoLOG~\citep{chen2026panolog} further adapts 3DGS to large-scale outdoor reconstruction from panoramic images through spatial partitioning. However, these representations mainly model observed regions or require repeated scene-specific optimization. They are not designed for fast reasoning over vast unobserved space. PIONEER uses a pretrained occupancy prior and Imagined Gaussians
to evaluate candidate spatial trajectories, and learns to select
search width and depth according to the mapping state and
predicted runtime.

\section{Method}

The key insight of this paper is that full spherical coverage makes
viewing direction redundant in the ideal coverage objective,
allowing planning to focus on sequences of observation positions.
PIONEER searches over spatial trajectories
$\pi_t=(\mathbf p_{t+1},\ldots,\mathbf p_{t+H})$, where
$\mathbf p_{t+h}\in\mathbb R^3$ is a candidate observation position
and $H$ is the number of future translational decisions considered
within one planning call.

\subsection{Preliminaries}
\label{sec:preliminaries}

\paragraph{Active Mapping.}
Active mapping selects observations sequentially to improve scene coverage.
At step $t$, a UAV acquires an RGB-D observation at camera pose
$\mathbf c_t \in \mathrm{SE}(3)$.
Let $\mathcal S_t$ denote the accumulated surface observations and
$\mathcal C_t = \{\mathbf c_1,\ldots,\mathbf c_t\}$ the corresponding
camera poses.
The agent updates its map and plans the next motion based on the
available observations.

\paragraph{Occupancy Prediction and Coverage Gain.}
To estimate the value of unexplored regions, an occupancy model
predicts the probability of surface occupancy at a query point
$\mathbf x \in \mathbb R^3$:
\begin{equation}
    \widehat{\sigma}_t(\mathbf x)
    =
    f_{\mathrm{occ}}
    \left(\mathbf x;\mathcal S_t,\mathcal C_t\right).
    \label{eq:occupancy_prediction}
\end{equation}
The predicted field is represented by Imagined Gaussians~\citep{li2026magician}.
Their opacity encodes occupancy probability, while
$\gamma_t=(\gamma_{t,j})_j$ denotes novelty:
$\gamma_{t,j}=0$ for observed geometry and $1$ for unobserved
predicted geometry.
Rendering this attribute with opacity and transmittance provides
a visibility-weighted estimate of unobserved geometry for
coverage evaluation.

\paragraph{Beam Search and Trajectory Planning.}
Planning over multiple future poses accounts for the coverage
obtained along a trajectory.
Beam search approximates this search by retaining the $K$ partial
trajectories with the highest accumulated gain at each of $H$
planning steps, where $K$ and $H$ denote the beam width and planning
depth, respectively.
Each trajectory maintains an independent copy of $\gamma_t$,
updated after each hypothetical observation to avoid counting
the same predicted surface repeatedly.
The agent executes the first motion of the selected trajectory
and replans after receiving a new observation.

\subsection{Panoramic Evidence and Occupancy Prior}
\label{sec:panoramic_occupancy}

\paragraph{Spherical Observation Model.}
A panoramic observation covers the viewing sphere from a single
camera center. To integrate evidence across directions in metric space,
its pixels are represented as calibrated rays:
\begin{equation}
\mathcal R_t=
\left\{(\mathbf d_{t,i}^{C},\rho_{t,i},m_{t,i},h_{t,i},
\omega_{t,i})\right\}_{i=1}^{N_t},
\label{eq:panoramic_rays}
\end{equation}
where $N_t$ is the total number of pixels in the panorama at step $t$,
and $i\in\{1,\ldots,N_t\}$ indexes a pixel and its corresponding ray.
For pixel $i$, $\mathbf d_{t,i}^{C}$ denotes the unit ray direction
in the camera frame, $\rho_{t,i}$ is the metric distance along the ray,
$m_{t,i}$ represents the depth validity indicator, $h_{t,i}$ denotes the surface-hit
indicator, and $\omega_{t,i}$ is the solid angle represented by that pixel.
Spherical calibration and depth conventions are provided in
Appendix~\ref{app:panoramic_observations}.

\paragraph{Panoramic Evidence Integration.}
Spatial reasoning across successive observations requires their
geometric evidence to share a common frame. For camera pose
$\mathbf c_t=(\mathbf R_t,\mathbf p_t)$, a valid surface hit
($m_{t,i}=h_{t,i}=1$) gives
\begin{equation}
\mathbf X_{t,i}
=\mathbf p_t+\rho_{t,i}\mathbf R_t\mathbf d_{t,i}^{C},
\label{eq:panoramic_registration}
\end{equation}
where $\mathbf X_{t,i}\in\mathbb R^3$ is the observed surface
point in world coordinates, and $\mathbf R_t$ maps camera
directions to the world frame. These registered surface points and the free-space evidence
along their rays are fused into the accumulated map:
\begin{equation}
\mathcal S_t
=\operatorname{Fuse}(\mathcal S_{t-1},\mathcal R_t,\mathbf c_t).
\label{eq:panoramic_surface_update}
\end{equation}
The map $\mathcal S_t$ stores surface centroids and observed occupancy
masks. Verified rays without a hit contribute free space up to the
sensing limit; invalid rays contribute no evidence. Consequently,
observations from different directions and positions jointly inform
occupancy prediction in a shared spatial map.

\paragraph{Occupancy Prediction.}
Even with full angular coverage, occluded surfaces remain unobserved.
To support coverage evaluation at candidate positions, a pretrained occupancy
prior~\citep{li2026magician} infers likely geometry from the accumulated
map and camera history $\mathcal C_t$, yielding
$\widehat\sigma_t(\mathbf x)
=f_{\mathrm{occ}}(\mathbf x;\mathcal S_t,\mathcal C_t)$.
Observed occupied and free voxels take precedence over predictions,
forming a fused field $\bar\sigma_t$.
Converting this field into Imagined Gaussians enables repeated coverage
evaluation through rasterization. Gaussian opacity encodes occupancy
confidence, while novelty identifies unobserved voxels. Known surfaces
retain opacity with zero novelty, preserving their occlusion of unseen
geometry without adding coverage credit.
This representation connects panoramic evidence at visited positions
to the potential value of future positions. The prediction interface
and Gaussian construction are detailed in
Appendix~\ref{app:occupancy_details}.

\begin{figure}[t]
    \centering
    \includegraphics[width=\textwidth]{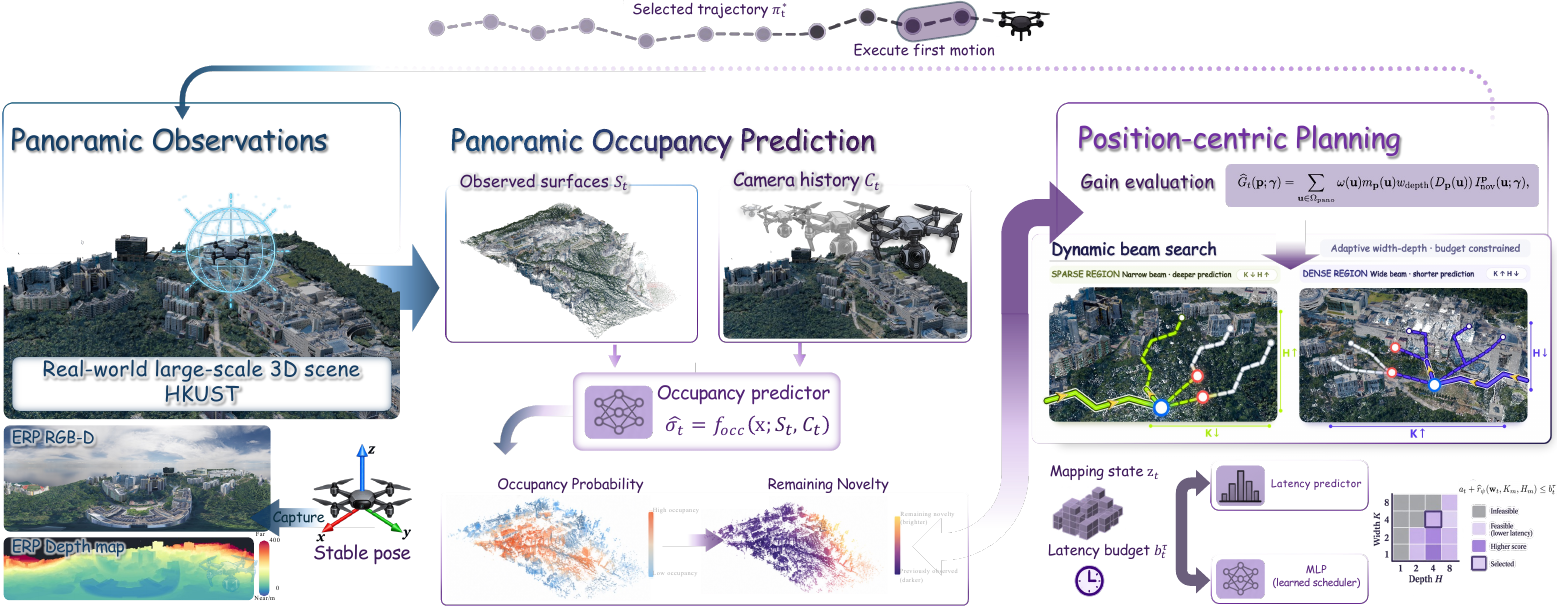}
    \caption{\textbf{PIONEER framework.} Panoramic observations update
the map and camera history. A pretrained occupancy prior supports
trajectory gain evaluation, while a learned scheduler uses the
mapping state and predicted runtime to select beam-search width
and depth. The first motion is executed before replanning.}
    \label{fig:framework-fig}
\end{figure}

\subsection{Position-Centric Trajectory Planning}
\label{sec:position_centric_planning}

\paragraph{Position-Centric Formulation.}
The full angular coverage of a panorama motivates organizing
information search around sensing positions. For fixed geometry and
novelty, let $g_t(\mathbf p,\mathbf d)$ denote the directional gain
density at position $\mathbf p$. A camera with rotation $\mathbf R$
and angular support $\chi$ has gain
\begin{equation}
G_t(\mathbf p,\mathbf R)
=\int_{\mathbb S^2}\chi(\mathbf R^{-1}\mathbf d)
g_t(\mathbf p,\mathbf d)\,\mathrm d\omega,
\label{eq:directional_coverage_gain}
\end{equation}
where $\mathrm{d}\omega$ denotes the solid angle element on the
unit sphere $\mathbb S^2$. With complete spherical support and sensing range and validity
independent of orientation, $\chi\equiv1$ gives
$G_t(\mathbf p,\mathbf R)=G_t(\mathbf p)$.
Thus, viewing direction is redundant in the ideal coverage objective.
PIONEER exploits this property by evaluating trajectories of
observation positions without enumerating viewing directions.
A fixed rendering orientation keeps discrete angular sampling
consistent. Camera rotation remains part of observation registration,
and motions remain subject to feasibility constraints.

\paragraph{Panoramic Coverage Gain.}
Each candidate position is scored by the novel geometry that a
panorama could reveal there. Rendering six cubemap faces of the
Imagined Gaussians at $\mathbf p$ and resampling them into equirectangular
projection (ERP) provides
novelty $I_{\mathrm{nov}}^{\mathbf p}$, metric range $D_{\mathbf p}$,
and validity $m_{\mathbf p}$ maps. The coverage surrogate is
\begin{equation}
\begin{aligned}
\widehat G_t(\mathbf p;\boldsymbol\gamma)
&=\sum_{\mathbf u\in\Omega_{\mathrm{pano}}}
\omega(\mathbf u)m_{\mathbf p}(\mathbf u)
w_{\mathrm{depth}}\!\left(D_{\mathbf p}(\mathbf u)\right)
I_{\mathrm{nov}}^{\mathbf p}(\mathbf u;\boldsymbol\gamma),\\
w_{\mathrm{depth}}(r)&=\min\{1,(r/r_0)^2\},
\end{aligned}
\label{eq:panoramic_coverage_gain}
\end{equation}
where $r_0$ is a fixed metric reference distance and invalid rays
contribute zero. Solid-angle weights compensate for ERP sampling
density, while the clipped range weighting reduces the preference for
nearby surfaces caused by their large angular footprint.
Gaussian opacity and compositing account for occupancy confidence
and occlusion, allowing all directions to contribute to one position
score.

\paragraph{Beam Search.}
Revealing occluded geometry may require intermediate moves with little
immediate gain. Beam search therefore evaluates the coverage accumulated
along a spatial trajectory $\pi_t=(\mathbf p_{t+1},\ldots,\mathbf p_{t+H})$:
\begin{equation}
U_t(\pi_t)=\sum_{h=1}^{H}
\widehat G_t\!\left(\mathbf p_{t+h};
\boldsymbol\gamma_t^{(h-1)}\right),
\label{eq:trajectory_utility}
\end{equation}
where $\boldsymbol\gamma_t^{(h-1)}$ is the branch novelty after its
first $h-1$ hypothetical observations.
Each branch expands through six axis-aligned translations, with
infeasible segments removed before scoring. Each child inherits its
parent's novelty vector; entries visible from its candidate position
are cleared after scoring.
This suppresses repeated coverage credit while retaining opacity for
occlusion. Geometry is shared across branches; only novelty changes
within the search. The $K$ highest scoring paths survive at each depth.
After depth $H$, the UAV executes the first motion of the best path
and acquires a new panorama to update the map and predictions before
replanning. The executed segment must lie in observed free space;
later hypothetical segments may use predicted free space.
Search details are given in Appendix~\ref{app:planning_analysis}, and
Section~\ref{sec:dynamic_scheduler} selects $K$ and $H$ using the planning budget and
predicted runtime.

\subsection{Dynamic Beam Search Scheduler}
\label{sec:dynamic_scheduler}

\paragraph{Configuration Selection.}
We adapt the beam width and planning depth to the current mapping state
and a prescribed latency budget $b_t^\tau$.
A lightweight 3D CNN $E_\theta$ encodes a voxel grid of predicted occupancy
and observed occupied and free space around the current UAV position into
$\mathbf z_t$.
A separate predictor fitted on the target hardware estimates an upper
quantile $\widehat r_\psi(\mathbf w_t,K,H)$ of the remaining runtime for
scheduling, search, and motion output, using observable workload
statistics $\mathbf w_t$.
Let $a_t$ be the elapsed time from receiving the observation to the start
of scheduling. For a finite catalogue $\{(K_m,H_m)\}_{m=1}^{M}$,
the admissible configuration indices are
\begin{equation}
    \mathcal F_t(b_t^\tau)
    =
    \left\{
        m\in\{1,\ldots,M\}:
        a_t+\widehat r_\psi(\mathbf w_t,K_m,H_m)
        \leq b_t^\tau
    \right\}.
    \label{eq:feasible_configurations}
\end{equation}
An MLP $h_\phi$ scores each configuration using $\mathbf z_t$ and a
normalized version of the remaining budget $b_t^\tau-a_t$.
A softmax over $\mathcal F_t$ defines probabilities $p_{t,m}$.
For a nonempty admissible set, we select
\begin{equation}
    m_t
    =\operatorname*{arg\,max}_{m\in\mathcal F_t(b_t^\tau)}p_{t,m},
    \qquad
    (K_t,H_t)=(K_{m_t},H_{m_t}),
    \label{eq:scheduler_selection}
\end{equation}
run spatial beam search, and execute its first motion before replanning.
If the set is empty, the configuration with the shortest predicted
runtime is used as a fallback. Admission is based on predicted
runtime and does not provide a hard deadline guarantee.

\paragraph{Offline Training.}
For each training state $i$ and sampled budget $b$ with
$\mathcal F_i(b)\ne\emptyset$, we compare admissible configurations from
the same initial map, UAV pose, and model state.
Each configuration is used for the first planning decision only.
The remaining $L-1$ motions follow a common reference policy that updates
observations and rechecks admission under the same budget $b$.
The utility $J_i(m;b)$ accumulates coverage improvements over the
same $L$ executed motions for every configuration, rewarding gains
earlier in the motion sequence. This supervision window is
independent of search depth $H$.
We form soft targets $q_i(m;b)\propto\exp(J_i(m;b)/T)$ over
$\mathcal F_i(b)$, where $T>0$ is a temperature, and jointly train the
spatial encoder and selection head:
\begin{equation}
    \mathcal L_{\mathrm{sched}}(\theta,\phi)
    =
    -\mathbb E_{(i,b)}
    \left[
        \sum_{m\in\mathcal F_i(b)}
        q_i(m;b)\log p_{i,m}(b)
    \right],
    \label{eq:scheduler_loss}
\end{equation}
where $p_{i,m}(b)$ is the scheduler probability at state $i$ under budget
$b$. The occupancy and latency predictors remain frozen.
Ground truth geometry is used only to evaluate offline coverage targets.
Latency profiling, network architecture, and rollout supervision are
detailed in Appendices~\ref{app:latency_model}
and~\ref{app:scheduler_training}.




\section{Dataset}
\label{sec:dataset}

\begin{figure}[t]
    \centering
    \includegraphics[width=\textwidth]{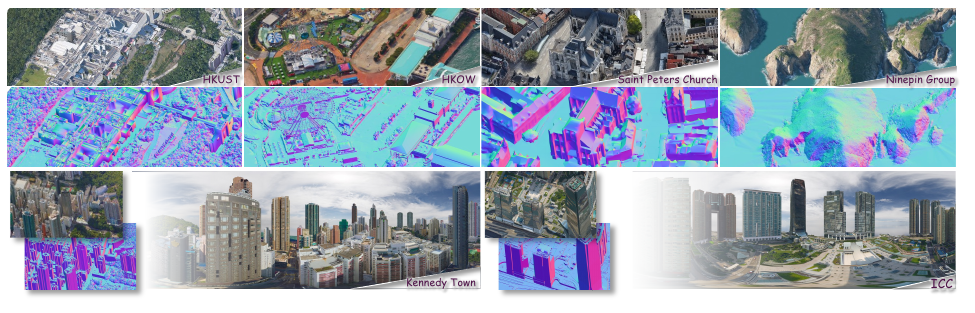}
    \caption{Representative scenes and aerial panoramic observations from the proposed dataset. Textured meshes and surface-normal visualizations illustrate diverse large-scale outdoor environments, including campuses, urban districts, and natural landscapes.}\vspace{-0.2in}
    \label{fig:dataset-fig}
\end{figure}

To evaluate the proposed method, we construct a dataset of large-scale
outdoor scenes for aerial active mapping and 3D reconstruction.
The underlying 3D assets are sourced from
Open3Dhk\footnote{Hong Kong Lands Department's 3D Digital Map:
\url{https://3d.map.gov.hk/}.}
and FUNES\footnote{\url{https://funes.world/}.}.
As illustrated in Figure~\ref{fig:dataset-fig}, the dataset spans
diverse environments, including campuses, urban districts, and
natural landscapes. Each scene includes a 3D mesh and its associated
textures, providing both geometry and appearance for rendering
observations at specified camera poses. We standardize scene geometry
and camera poses to a common metric scale, ensuring consistent
spatial measurements across scenes.

For each scene, we render $360^{\circ}\times180^{\circ}$ panoramic
images and perspective images from multiple aerial viewpoints,
and provide the corresponding camera parameters.
The perspective observations are accompanied by COLMAP-format files
to facilitate reconstruction using existing
pipelines~\citep{schoenberger2016sfm,kerbl2023gaussian,guedon2025milo}.
Together, the textured scene assets and multi-view observations
support a complete workflow from online viewpoint selection and
observation acquisition to scene reconstruction and evaluation.

\section{Experiments}
\label{sec:experiments}

\subsection{Experimental Setup}
\label{sec:experimental_setup}

\paragraph{Settings.}
We evaluate PIONEER on HKUST, ICC, Ninepin Group, and Kennedy Town. Each fixed-budget comparison uses a common computation budget across methods within each scene. Coverage and reconstruction are evaluated using only observations acquired within that budget. Scene geometry and camera poses are calibrated in meters. All methods use translation increments of 20\,m along each horizontal axis and 5\,m along the vertical axis. PIONEER uses panoramic RGB-D observations with known camera poses and simulator-provided depth. Each observation comprises six co-located cubemap faces, each rendered at $1024\times1024$ pixels with a $90^\circ\times90^\circ$ field of view, jointly providing $360^\circ\times180^\circ$ angular coverage. Each evaluation run performs scene rendering and online planning on one NVIDIA GeForce RTX 3090 GPU (24 GB). The seven available GPUs are used to parallelize independent runs.

\paragraph{Metrics.}
We report surface coverage at the common time limit (Cover.) and normalized area under the coverage--time curve (AUC), measuring mapping completeness and coverage accumulation within the same exploration time budget. Reconstruction quality is evaluated using structural similarity (SSIM), peak signal-to-noise ratio (PSNR), learned perceptual image patch similarity (LPIPS), and geometric accuracy (Acc.). The first three measure rendering quality, whereas Acc. measures geometric agreement with the reference mesh. We use MILo~\citep{guedon2025milo} to reconstruct meshes from the images acquired within each scene's common exploration time budget.

\paragraph{Baselines.}
We compare against SCONE~\citep{guedon2022scone}, which predicts
next-view coverage gains through volumetric integration;
MACARONS~\citep{guedon2023macarons}, which learns reconstruction
and coverage anticipation through online RGB self-supervision;
and MAGICIAN~\citep{li2026magician}, which uses Imagined Gaussians
to evaluate trajectory coverage gains in beam search. We additionally evaluate Pano-SCONE, Pano-MACARONS, and Pano-MAGICIAN using the same six-face panoramic RGB-D observation
configuration as PIONEER. PIONEER-Fix uses constant beam width $K$ and search depth $H$,
whereas PIONEER-DBS selects both through the learned scheduler.

\begin{figure}[t]
    \centering
    \includegraphics[width=\textwidth]{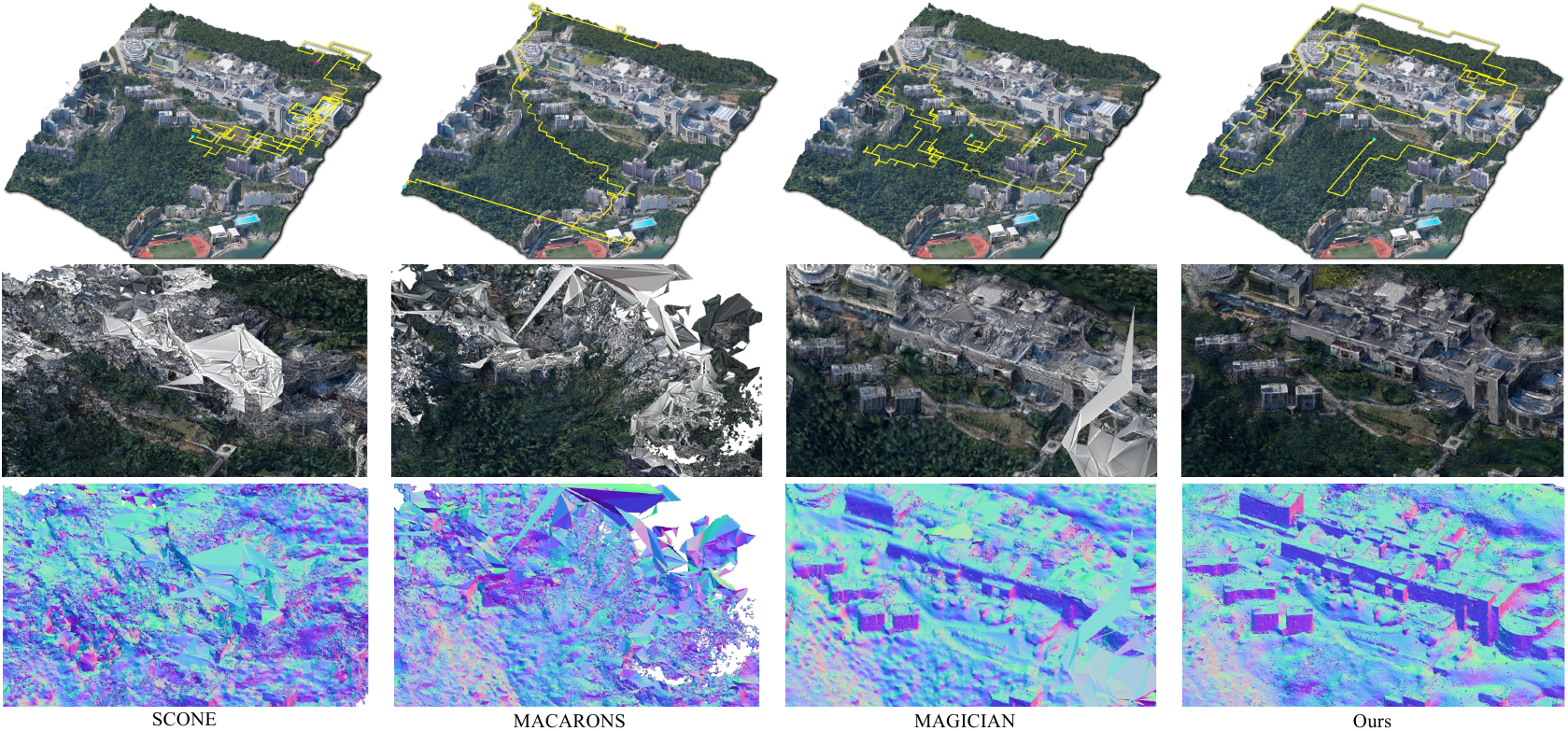}
    \caption{\textbf{Qualitative comparison on HKUST.}
    From top to bottom: exploration trajectories, textured MILo
    reconstructions, and surface normal maps.
    PIONEER achieves broader spatial coverage and preserves more
    complete building geometry with fewer visible artifacts.}\vspace{-0.2in}
    \label{fig:qualitative_reconstruction}
\end{figure}

\subsection{Exploration and Reconstruction Results}
\label{sec:main_experimental_results}

\paragraph{Quantitative results.}
B1 and B2 indicate the top two performed starting points. Under the same exploration time budget within each scene,
PIONEER achieves the highest AUC, coverage, PSNR, and geometric
accuracy in all eight reported settings in Table~\ref{tab:main_results}.
Relative to MAGICIAN, coverage increases by 21.03--30.04 percentage
points and PSNR by 1.25--4.28 dB. PIONEER also obtains the best SSIM
and LPIPS in six of the eight settings for each metric.
MAGICIAN retains higher SSIM on Kennedy Town and lower LPIPS at
HKUST B1 and Kennedy Town B1. 

\begin{table}[htbp]
    \centering
    \caption{\textbf{Exploration and reconstruction under matched time
budgets.} All methods share the same exploration time limit within
each scene. Dark/light purple denotes the best/second-best result
in each scene and reported setting.}
    \label{tab:main_results}

    \scriptsize
    \setlength{\tabcolsep}{1.5pt}
    \renewcommand{\arraystretch}{1.0}
    \setlength{\aboverulesep}{0.6pt}
    \setlength{\belowrulesep}{0.8pt}
    \setlength{\dashlinedash}{1.5pt}
    \setlength{\dashlinegap}{1.2pt}

    \begin{tabular*}{\textwidth}{
        @{\extracolsep{\fill}}ll*{6}{c}:*{6}{c}@{}
    }
        \toprule
        \multirow{2}{*}{\textbf{Scene}}
        & \multirow{2}{*}{\textbf{Method}}
        & \multicolumn{6}{c:}{\textbf{B1}}
        & \multicolumn{6}{c}{\textbf{B2}} \\
        \cmidrule(lr){3-8}\cmidrule(lr){9-14}

        & & AUC$\uparrow$ & Cover. (\%)$\uparrow$
          & SSIM$\uparrow$ & PSNR$\uparrow$
          & LPIPS$\downarrow$ & Acc. (\%)$\uparrow$
          & AUC$\uparrow$ & Cover. (\%)$\uparrow$
          & SSIM$\uparrow$ & PSNR$\uparrow$
          & LPIPS$\downarrow$ & Acc. (\%)$\uparrow$ \\
        \midrule

        \multirow{4}{*}{HKUST}
        & SCONE
        & 0.278 & 46.065 & 0.486 & 11.737 & 0.456 & 91.221
        & 0.233 & 45.332 & 0.437 & 10.826 & 0.479 & 89.531 \\

        & MACARONS
        & 0.324 & 48.081 & 0.478 & 11.560 & 0.513 & 93.902
        & 0.298 & 50.523 & 0.482 & 12.014 & 0.425 & 93.272 \\

        & MAGICIAN
        & \pioneersecond{0.335} & \pioneersecond{70.776}
        & \pioneersecond{0.545} & \pioneersecond{14.489}
        & \pioneerbest{0.369} & \pioneersecond{98.362}
        & \pioneersecond{0.332} & \pioneersecond{60.468} 
        & \pioneersecond{0.517} & \pioneersecond{13.962}
        & \pioneersecond{0.384} & \pioneersecond{96.644} \\

        & \textbf{PIONEER}
        & \pioneerbest{0.727} & \pioneerbest{91.804}
        & \pioneerbest{0.607} & \pioneerbest{17.087}
        & \pioneersecond{0.377} & \pioneerbest{99.417}
        & \pioneerbest{0.681} & \pioneerbest{87.656}
        & \pioneerbest{0.579} & \pioneerbest{16.257}
        & \pioneerbest{0.381} & \pioneerbest{98.460} \\
        \midrule

        \multirow{4}{*}{ICC}
        & SCONE
        & 0.255 & 45.263 & 0.485 & \pioneersecond{10.932}
        & 0.490 & 92.137
        & 0.190 & 38.381 & 0.396 & 10.230 & 0.494 & 90.736 \\
  
        & MACARONS
        & 0.134 & 27.954 & 0.378 & 9.171 & 0.531 & 75.095
        & 0.111 & 22.866 & 0.341 & 9.058 & 0.565 & 72.162 \\

        & MAGICIAN
        & \pioneersecond{0.325} & \pioneersecond{51.917} 
        & \pioneersecond{0.532} & 10.724
        & \pioneersecond{0.413} & \pioneersecond{98.878}
        & \pioneersecond{0.331} & \pioneersecond{50.568} 
        & \pioneersecond{0.528} & \pioneersecond{10.836}
        & \pioneersecond{0.436} & \pioneersecond{97.925} \\

        & \textbf{PIONEER}
        & \pioneerbest{0.575} & \pioneerbest{79.839} 
        & \pioneerbest{0.576} & \pioneerbest{15.005}
        & \pioneerbest{0.385} & \pioneerbest{98.940}
        & \pioneerbest{0.603} & \pioneerbest{76.011} 
        & \pioneerbest{0.581} & \pioneerbest{14.961}
        & \pioneerbest{0.402} & \pioneerbest{98.687} \\
        \midrule

        \multirow{4}{*}{\shortstack[l]{Ninepin\\Group}}
        & SCONE
        & 0.218 & 30.367 & 0.641 & 11.308 & \pioneersecond{0.440} & 96.833
        & 0.119 & 29.742 & 0.463 & 10.035 & 0.558 & 87.528 \\

        & MACARONS
        & 0.150 & 23.193 & 0.634 & 9.750 & 0.547 & 89.942
        & 0.094 & 13.976 & 0.394 & 8.609 & 0.583 & 87.081 \\

        & MAGICIAN
        & \pioneersecond{0.319} & \pioneersecond{53.529}
        & \pioneersecond{0.683} & \pioneersecond{14.056} 
        & 0.449 & \pioneersecond{97.764}
        & \pioneersecond{0.307} & \pioneersecond{53.380} 
        & \pioneersecond{0.679} & \pioneersecond{13.924} 
        & \pioneersecond{0.457} & \pioneersecond{97.343} \\

        & \textbf{PIONEER}
        & \pioneerbest{0.529} & \pioneerbest{83.572}
        & \pioneerbest{0.742} & \pioneerbest{16.570} 
        & \pioneerbest{0.359} & \pioneerbest{98.499}
        & \pioneerbest{0.410} & \pioneerbest{82.886} 
        & \pioneerbest{0.720} & \pioneerbest{16.375} 
        & \pioneerbest{0.354} & \pioneerbest{98.519} \\
        \midrule

        \multirow{4}{*}{\shortstack[l]{Kennedy\\Town}}
        & SCONE
        & \pioneersecond{0.457} & 59.086 & 0.330 & 10.623 & 0.543 & \pioneersecond{93.976}
        & 0.301 & 54.885 & 0.306 & 10.178 & 0.592 & 89.439 \\

        & MACARONS
        & 0.157 & 22.889 & 0.388 & 10.792 & 0.545 & 72.140
        & 0.148 & 20.907 & 0.295 & 10.720 & 0.623 & 70.766 \\

        & MAGICIAN
        & 0.409 & \pioneersecond{65.645} 
        & \pioneerbest{0.424} & \pioneersecond{12.385} 
        & \pioneerbest{0.481} & 93.326
        & \pioneersecond{0.426} & \pioneersecond{58.596} 
        & \pioneerbest{0.408} & \pioneersecond{12.197} 
        & \pioneersecond{0.542} & \pioneersecond{93.805} \\

        & \textbf{PIONEER}
        & \pioneerbest{0.679} & \pioneerbest{89.264} & \pioneersecond{0.419} & \pioneerbest{13.781} & \pioneersecond{0.518} & \pioneerbest{95.104}
        & \pioneerbest{0.687} & \pioneerbest{88.541} 
        & \pioneersecond{0.397} & \pioneerbest{13.451} & \pioneerbest{0.526} & \pioneerbest{94.374} \\
        \bottomrule
    \end{tabular*}
\end{table}

With panoramic observations, both PIONEER variants outperform
the adapted baselines across all reported metrics as shown in Table~\ref{tab:pano_results}.
Relative to Pano-MAGICIAN, PIONEER-DBS improves final coverage by
4.10--11.78 percentage points and AUC by 0.157--0.236.
DBS further improves AUC over the fixed variant in all scenes,
although PIONEER-Fix retains slightly higher final coverage and
PSNR on Ninepin Group.

\begin{table}[htbp]
    \centering
    \caption{\textbf{Exploration and reconstruction comparison among panoramic methods under matched time budgets.} Results are averaged over five starting positions.}
    \label{tab:pano_results}

    \scriptsize
    \setlength{\tabcolsep}{2pt}
    \renewcommand{\arraystretch}{1.05}
    \setlength{\aboverulesep}{0.6pt}
    \setlength{\belowrulesep}{0.8pt}

    \begin{tabular*}{\textwidth}{@{\extracolsep{\fill}}ll*{6}{c}@{}}
        \toprule
        \multirow{2}{*}{\textbf{Scene}}
        & \multirow{2}{*}{\textbf{Method}}
        & \multicolumn{6}{c}{\textbf{Average}} \\
        \cmidrule(lr){3-8}
        & & AUC$\uparrow$ & Cover. (\%)$\uparrow$
          & SSIM$\uparrow$ & PSNR (dB)$\uparrow$
          & LPIPS$\downarrow$ & Acc. (\%)$\uparrow$ \\
        \midrule

        \multirow{5}{*}{HKUST}
        & Pano-SCONE
        & 0.283 & 57.190 & 0.498 & 12.933 & 0.447 & 92.070 \\
        & Pano-MACARONS
        & 0.419 & 63.676 & 0.505 & 13.888 & 0.412 & 95.562 \\
        & Pano-MAGICIAN
        & 0.484 & 82.459 & 0.553 & 16.339 & 0.393 & 98.660 \\
        & PIONEER-FIX
        & \pioneersecond{0.701}
        & \pioneersecond{89.288}
        & \pioneersecond{0.595}
        & \pioneersecond{16.688}
        & \pioneersecond{0.381}
        & \pioneersecond{99.142} \\
        & \textbf{PIONEER-DBS}
        & \pioneerbest{0.720}
        & \pioneerbest{90.502}
        & \pioneerbest{0.604}
        & \pioneerbest{16.903}
        & \pioneerbest{0.378}
        & \pioneerbest{99.300} \\
        \midrule

        \multirow{5}{*}{ICC}
        & Pano-SCONE
        & 0.303 & 57.038 & 0.499 & 12.045 & 0.481 & 92.930 \\
        & Pano-MACARONS
        & 0.341 & 61.282 & 0.509 & 12.443 & 0.454 & 94.540 \\
        & Pano-MAGICIAN
        & 0.389 & 68.749 & 0.538 & 13.652 & 0.419 & 98.897 \\
        & PIONEER-FIX
        & \pioneersecond{0.555}
        & \pioneersecond{77.410}
        & \pioneersecond{0.559}
        & \pioneersecond{14.660}
        & \pioneersecond{0.402}
        & \pioneersecond{98.908} \\
        & \textbf{PIONEER-DBS}
        & \pioneerbest{0.566}
        & \pioneerbest{79.122}
        & \pioneerbest{0.572}
        & \pioneerbest{14.885}
        & \pioneerbest{0.391}
        & \pioneerbest{98.930} \\
        \midrule

        \multirow{5}{*}{\shortstack[l]{Ninepin\\Group}}
        & Pano-SCONE
        & 0.239 & 51.810 & 0.650 & 12.781 & 0.432 & 96.900 \\
        & Pano-MACARONS
        & 0.273 & 58.598 & 0.673 & 13.217 & 0.420 & 97.438 \\
        & Pano-MAGICIAN
        & 0.338 & 77.252 & 0.697 & 15.286 & 0.398 & 97.893 \\
        & PIONEER-FIX
        & \pioneersecond{0.510}
        & \pioneerbest{82.108}
        & \pioneersecond{0.727}
        & \pioneerbest{16.558}
        & \pioneersecond{0.373}
        & \pioneersecond{98.151} \\
        & \textbf{PIONEER-DBS}
        & \pioneerbest{0.525}
        & \pioneersecond{81.352}
        & \pioneerbest{0.736}
        & \pioneersecond{16.350}
        & \pioneerbest{0.366}
        & \pioneerbest{98.408} \\
        \midrule

        \multirow{5}{*}{\shortstack[l]{Kennedy\\Town}}
        & Pano-SCONE
        & 0.463 & 60.562 & 0.345 & 10.844 & 0.539 & 94.063 \\
        & Pano-MACARONS
        & 0.485 & 63.220 & 0.396 & 11.129 & 0.530 & 94.402 \\
        & Pano-MAGICIAN
        & 0.516 & 76.845 & 0.407 & 13.459 & 0.526 & 94.636 \\
        & PIONEER-FIX
        & \pioneersecond{0.655}
        & \pioneersecond{86.119}
        & \pioneersecond{0.411}
        & \pioneersecond{13.548}
        & \pioneersecond{0.522}
        & \pioneersecond{94.847} \\
        & \textbf{PIONEER-DBS}
        & \pioneerbest{0.673}
        & \pioneerbest{88.623}
        & \pioneerbest{0.418}
        & \pioneerbest{13.716}
        & \pioneerbest{0.519}
        & \pioneerbest{94.999} \\
        \bottomrule
    \end{tabular*}
\end{table}

\paragraph{Qualitative results.}
Figure~\ref{fig:qualitative_reconstruction} compares exploration
trajectories and MILo reconstructions on HKUST.
PIONEER explores a broader portion of the campus and produces
more complete building structures with fewer prominent geometric
artifacts in the displayed region.
The normal maps further show better preserved building boundaries
and more coherent surfaces.
These observations suggest that broader spatial coverage supplies
more complete visual evidence for reconstruction. Additional comparisons, including reconstructions from panoramic methods, are provided in Appendix~\ref{app:experiment} (Figure~\ref{fig:pano_reconstruction}).

\subsection{Efficiency Study}

\begin{figure}[htbp]
    \centering
    \includegraphics[width=\linewidth]{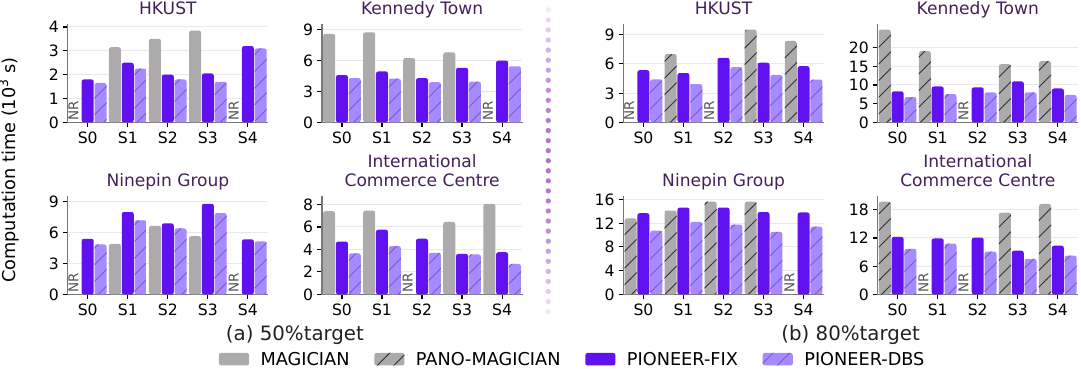}
    \caption{
    Exploration efficiency at two coverage targets.
    Computation time to reach (a) 50\% and (b) 80\% surface coverage
    from five starting positions per scene.
    MAGICIAN is evaluated in (a), Pano-MAGICIAN in (b), and both
    PIONEER variants in both panels.
    NR denotes that the target is not reached.
    }
    \label{fig:latency_ablation}
\end{figure}

Figure~\ref{fig:latency_ablation} reports computation time to reach
50\% and 80\% surface coverage from five starting positions per scene.
The 50\% target supports comparison with perspective MAGICIAN,
whose attainable coverage is more limited, while the 80\% target
evaluates the panoramic methods.
PIONEER-DBS reduces time relative to PIONEER-Fix at both targets
across all starting positions.
At 80\%, it reaches the target from every starting position and
is faster than Pano-MAGICIAN wherever the baseline succeeds.
MAGICIAN remains faster at S1 and S3 on Ninepin Group
at the 50\% target.


The improvements at both coverage targets highlight the importance
of allocating computation across successive planning decisions.
Under a finite computation budget, more extensive search at the
current step leaves less time for subsequent observations and map
updates.
DBS therefore conditions search effort on the mapping state,
balancing spatial look-ahead with the cost of obtaining the next
planning decision.

\begin{figure}[htbp]
    \centering
    \includegraphics[width=\linewidth]
    {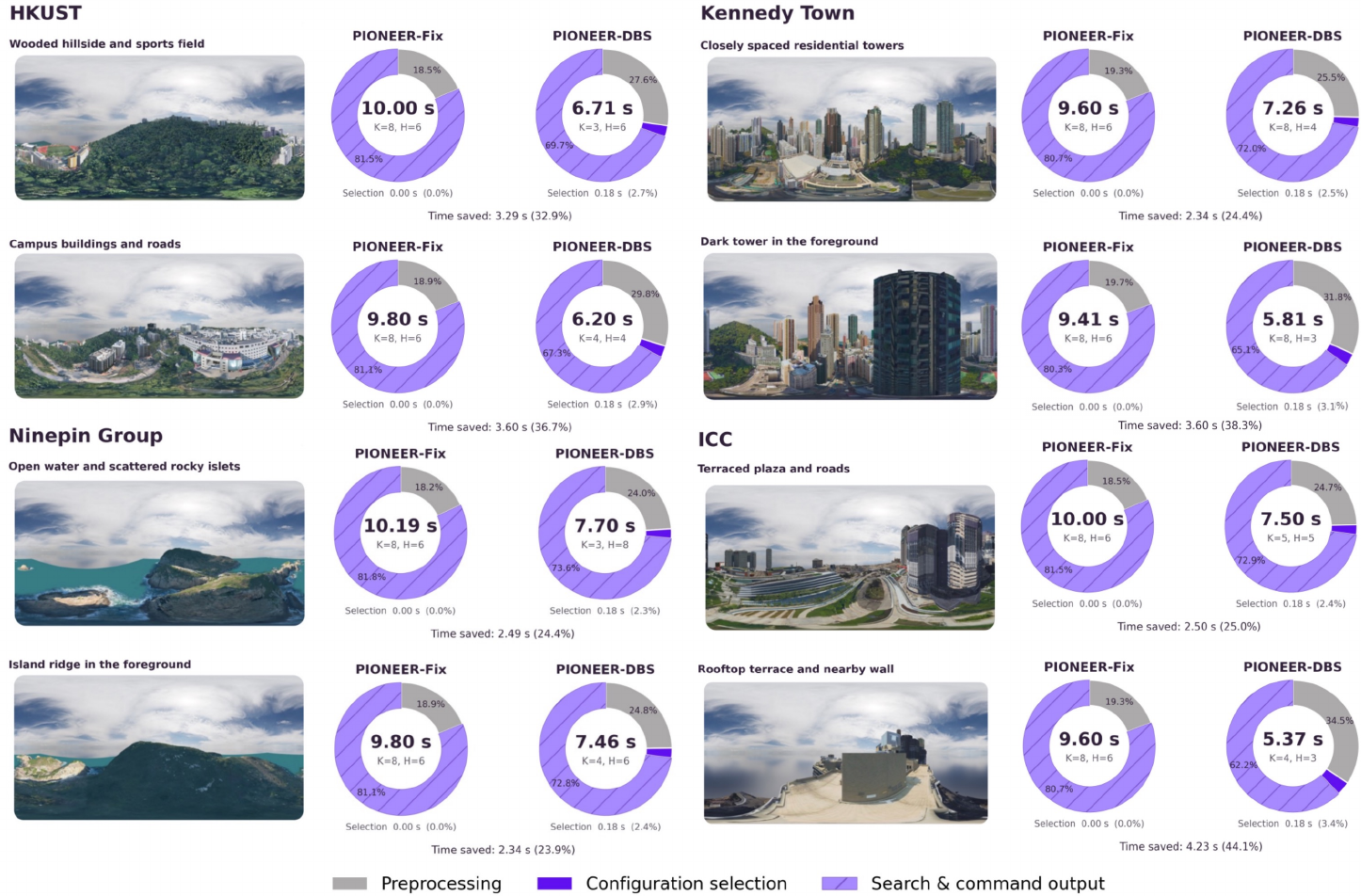}
    \caption{\textbf{Computation and planning time comparison at same decision point.} Each panoramic observation is paired with PIONEER-Fix and
    PIONEER-DBS evaluated from the same mapping state.
    The charts report preprocessing, configuration selection,
    and search with command output.
    Centers show total latency and the selected $(K,H)$.}
    \label{fig:DBS_ablation}
\end{figure}

Figure~\ref{fig:DBS_ablation} compares per-decision planning
time at eight selected mapping states.
DBS varies search width and depth across states, with configuration
selection accounting for 2.3--3.4\% of its planning time;
the reduced search cost yields a 23.9--44.1\% reduction in total
planning latency in these cases.

In the open-water Ninepin Group example, DBS changes $(K,H)$
from $(8,6)$ to $(3,8)$, evaluating fewer trajectory alternatives
while extending spatial look-ahead.
For the Kennedy Town example with a dark foreground tower,
DBS instead selects $(8,3)$, retaining the search width while
shortening the planning horizon.
These contrasting configurations illustrate how DBS adjusts
the balance between the number of spatial alternatives and
look-ahead depth according to the mapping state, achieving lower
latency with different allocations of search effort.

\section{Conclusion}

We presented PIONEER, a panoramic active mapping framework for
large-scale aerial exploration. Full angular coverage enables
position-centric trajectory planning, while a pretrained occupancy
prior supports reasoning about unseen geometry.
A learned scheduler uses the mapping state and predicted runtime
to select beam-search width and depth. Evaluation in our
metric-calibrated environments shows improved coverage and
reconstruction quality under matched exploration time budgets,
with further efficiency gains from dynamic search allocation. Looking ahead, advances in panoramic depth estimation~\citep{PanoDepth_2026_CVPR} open opportunities to extend PIONEER toward RGB-based panoramic exploration. Integrating these models could reduce reliance on directly measured depth and facilitate deployment with panoramic cameras in real-world aerial environments.

\subsection*{AI use statement}

In this work, we used generative AI tools only to polish the writing,
generate individual graphical elements (e.g., UAV icons) to improve
the visual presentation of the framework diagram, and assist with
adapting existing code across different scenes. The final teaser figure,
framework diagram, and all other figures were manually designed and
assembled by the authors, with AI-generated visual content limited to
the individual elements described above. We did not use generative AI
to conceive the research ideas or develop the initial code framework.
We reviewed all AI-assisted work, including textual revisions, graphical
elements, and code adaptations, for accuracy and consistency with the
intended scientific content and implementation. We take full
responsibility for the final content of this work, including all text,
claims, code, and visual materials produced with the assistance of
generative AI.

\subsection*{Reproducibility statement}

The appendix provides observation geometry, search algorithms,
scheduler supervision, evaluation protocols, and implementation
settings. These include the time accounting, reconstruction inputs,
and data partitions used in our experiments.
We will publicly release the source code and dataset after the
review decisions are announced.

\bibliography{iclr2027_conference}
\bibliographystyle{iclr2027_conference}

\appendix

\section{Appendix}
\label{app:appendix}

\subsection{Method}
\label{app:method}

This appendix provides the geometric derivations, search analysis, and
training protocol underlying PIONEER. We use $K$ for beam width, $H$ for
search depth, $L$ for the number of executed motions in an oracle rollout,
and $b_t^\tau$ for the latency budget of a single planning decision.
Observed geometry is updated from acquired measurements. Predicted
geometry supports planning, while hypothetical observations modify only
the novelty state of the corresponding search branch.

\subsubsection{Panoramic Observation Geometry}
\label{app:panoramic_observations}

\paragraph{Spherical projection and integration.}
We use central equirectangular panoramas with full $360^\circ\times180^\circ$
coverage. Camera axes point right, down, and forward along $x$, $y$, and
$z$, respectively. For a panorama of size $W_{\mathrm{img}}\times
H_{\mathrm{img}}$, pixel $(u,v)$ defines
\begin{equation}
\lambda_u=2\pi\left(\frac{u+1/2}{W_{\mathrm{img}}}-\frac12\right),
\qquad
\varphi_v=\pi\left(\frac12-\frac{v+1/2}{H_{\mathrm{img}}}\right),
\label{eq:app:erp_angles}
\end{equation}
and the unit ray
\begin{equation}
\mathbf d^C(u,v)=
\left[\cos\varphi_v\sin\lambda_u,\,
-\sin\varphi_v,\,\cos\varphi_v\cos\lambda_u\right]^{\top}.
\label{eq:app:erp_ray}
\end{equation}
Horizontal coordinates wrap periodically across the panorama seam.
To integrate gain over viewing directions, we assign each pixel its exact
solid angle:
\begin{equation}
\omega(u,v)=\frac{4\pi}{W_{\mathrm{img}}}
\sin\!\left(\frac{\pi}{2H_{\mathrm{img}}}\right)\cos\varphi_v,
\qquad \sum_{u,v}\omega(u,v)=4\pi.
\label{eq:app:solid_angle}
\end{equation}
These weights compensate for the dense angular sampling near the poles,
so candidate scores reflect spherical coverage rather than ERP pixel count.

\paragraph{Metric depth and observed map.}
Our observation interface stores metric ray range $\rho_t(u,v)$ together
with validity and surface-hit flags. Poses and depths are exported in a
common coordinate convention and in meters. With camera position
$\mathbf p_t$ and camera-to-world rotation $\mathbf R_t$, a valid surface
hit gives
\begin{equation}
\mathbf X_t(u,v)
=\mathbf p_t+\rho_t(u,v)\mathbf R_t\mathbf d^C(u,v).
\label{eq:app:registration}
\end{equation}
Only finite surface hits in the sensing interval $[r_{\min},r_{\max}]$
produce surface points. A ray verified by the simulator to have no hit
within $r_{\max}$ records free space up to that range without adding a
surface. Invalid rays update neither occupancy nor free space, so missing
depth is never interpreted as a clear path.
We fuse surface points on a fixed metric voxel grid with spacing $\delta$,
retaining their centroid in each occupied voxel. Voxels traversed before
the hit voxel are marked free; occupied evidence takes precedence over
free evidence. The observed representation
$\mathcal S_t$ stores these surface centroids and occupancy masks.
This shared map supplies geometric evidence to occupancy prediction and
the observed-space channels to the scheduler.

\begin{figure}[htbp]
    \centering
    \includegraphics[width=\textwidth]{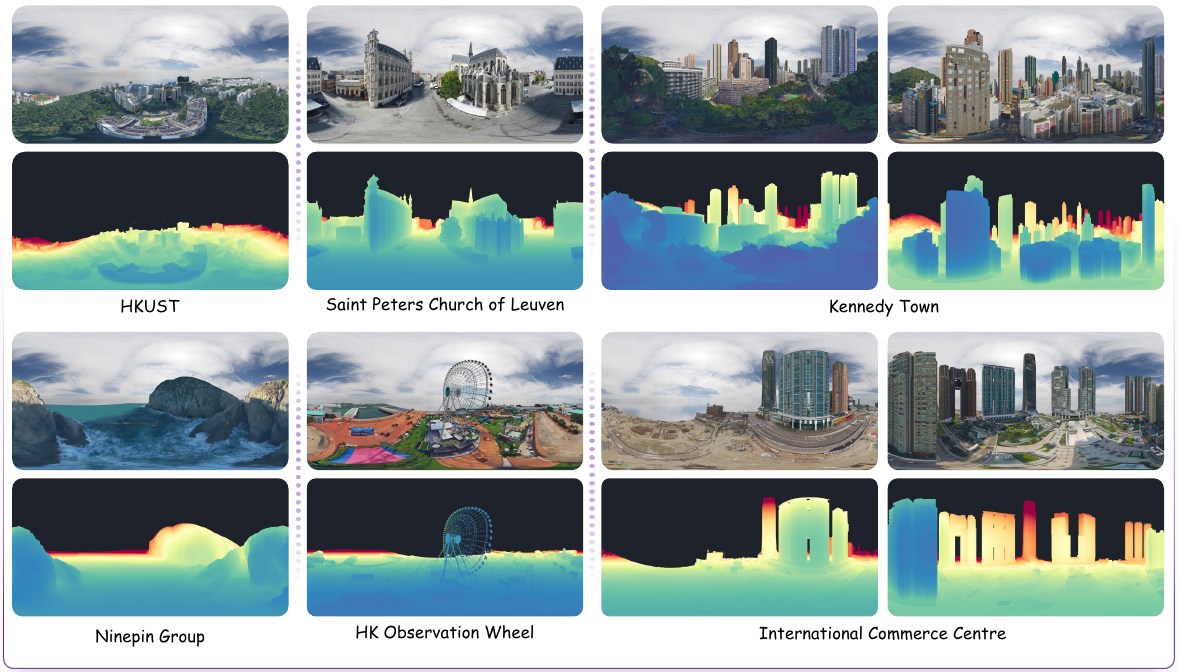}
    \caption{\textbf{Panoramic RGB-D observations across diverse scenes.}
Each pair shows an RGB panorama (top) and its corresponding
color-coded ray-range map (bottom) in equirectangular projection,
with $360^\circ\times180^\circ$ coverage.}
    \label{fig:ERP+Depth}
\end{figure}

\subsubsection{Occupancy Prediction and Imagined Gaussians}
\label{app:occupancy_details}

\paragraph{Occupancy prior.}
Given the accumulated map $\mathcal S_t$ and camera history
$\mathcal C_t$, a pretrained occupancy model~\citep{li2026magician}
estimates occupancy confidence at query points, including those
in occluded regions:
\begin{equation}
\widehat\sigma_t(\mathbf x)
=f_{\mathrm{occ}}(\mathbf x;\mathcal S_t,\mathcal C_t)\in[0,1].
\label{eq:app:occupancy_interface}
\end{equation}
We use the pretrained weights directly and keep them fixed
throughout scheduler training and exploration.
The network consumes surface coordinates and camera history
$\mathcal C_t$; RGB is reserved for reconstruction.
For each query, self-attention and pooling encode its nearest surface
neighbors at several point-cloud resolutions. These features are
concatenated with a pooled neighborhood feature, a query embedding, and
spherical harmonic coefficients of the acquired viewing directions.
An MLP produces the occupancy estimate, clipped to $[0,1]$.

Queries are processed in local prediction boxes. Surface and query
coordinates are centered at the box center and divided by its diagonal;
view directions use the same coordinate frame. The directional history
records acquired rays that reach each query, including measured free
space. Empty neighborhoods receive the neutral value $1/2$.
This local normalization preserves the pretrained model's input scale
while all planning distances remain metric. Predictions are cached by
spatial block and refreshed when the block's input surface or viewing
history changes; newly activated blocks are queried on demand.
The occupancy prior supplies geometric hypotheses; the separately trained
3D CNN scheduler allocates search computation.

\paragraph{A shared Gaussian representation.}
We query a fixed lattice aligned with the world axes within a local volume
covering the maximum supported search horizon and sensing range. For translation
length $\ell$ and maximum depth $H_{\max}$, a volume containing the ball
of radius $H_{\max}\ell+r_{\max}$ around $\mathbf p_t$ covers all scored
rays. Lattice spacing is $\delta$, and observed evidence overrides
predictions in the corresponding voxels:
\begin{equation}
\bar\sigma_t(\mathbf x)=
\begin{cases}
1, & \mathbf x\text{ lies in an observed occupied voxel},\\
0, & \mathbf x\text{ lies in an observed free voxel},\\
\widehat\sigma_t(\mathbf x), & \text{otherwise}.
\end{cases}
\label{eq:app:fused_occupancy}
\end{equation}
Each retained voxel contains one Gaussian:
\begin{equation}
\mathcal G_{t,j}
=\left(\mathbf x_{t,j},\frac{\delta^2}{4}\mathbf I_3,
\bar\sigma_t(\mathbf x_{t,j}),\gamma_{t,j}\right).
\label{eq:app:imagined_gaussian}
\end{equation}
Its center is the observed surface centroid when available and the voxel
center otherwise. We retain all observed occupied voxels and unobserved
voxels whose occupancy exceeds a fixed threshold $\alpha_{\min}$.
At the start of each planning call, $\gamma_{t,j}$ is initialized
to zero for observed voxels and one for unobserved predicted voxels. Observed geometry therefore replaces its imagined counterpart
instead of introducing a duplicate occluder. Fixed isotropic scales avoid
Gaussian optimization during planning and keep the proxy resolution
consistent across views.

\paragraph{Panoramic gain rendering.}
At each candidate position, we rasterize six cubemap faces with a common
center and $90^\circ$ fields of view, then resample them into ERP maps.
Each spherical ray selects the face with the largest absolute direction
component. Novelty uses bilinear sampling across adjacent faces; depth and
validity use nearest sampling to avoid mixing distinct surfaces.
With zero background, novelty is composited as
\begin{equation}
I_{\mathrm{nov}}^{\mathbf p}(\mathbf u;\boldsymbol\gamma)
=\sum_j T_j^{\mathbf p}(\mathbf u)
a_j^{\mathbf p}(\mathbf u)\gamma_j,
\qquad
T_j^{\mathbf p}(\mathbf u)
=\prod_{k<j}\left(1-a_k^{\mathbf p}(\mathbf u)\right),
\label{eq:app:novelty_compositing}
\end{equation}
Here, $p$ is the candidate position, $u$ indexes a pixel, and
$\gamma_j$ is the current branch-specific novelty of Gaussian $j$,
with time and branch indices omitted.
The factor $a_j^p(u)$ combines Gaussian opacity and its projected
footprint, while $T_j^p(u)$ accounts for attenuation by preceding
Gaussians ordered from front to back.
Thus, $I_{\mathrm{nov}}^p$ renders visible novelty rather than RGB
appearance; observed Gaussians contribute no novelty but retain
their occlusion.
Compositing stops at $r_{\max}$ along each ray.
We use median termination depth, defined by accumulated opacity reaching
$1/2$. The depth is invalid if this level is not reached.
Face-axis depth $z$ is converted to ray range using
$\rho=z/(\mathbf e_3^{\top}\mathbf d^F)$, where $\mathbf d^F$ is the unit
ray in that face's camera frame. This defines the rendered range map
$D_{\mathbf p}$ and validity mask $m_{\mathbf p}$, which also excludes
ranges outside $[r_{\min},r_{\max}]$.

The gain estimator is
\begin{equation}
\begin{aligned}
\widehat G_t(\mathbf p;\boldsymbol\gamma)
&=\sum_{\mathbf u}\omega(\mathbf u)m_{\mathbf p}(\mathbf u)
w_{\mathrm{depth}}\!\left(D_{\mathbf p}(\mathbf u)\right)
I_{\mathrm{nov}}^{\mathbf p}(\mathbf u;\boldsymbol\gamma),\\
w_{\mathrm{depth}}(r)&=\min\!\left\{1,(r/r_0)^2\right\},
\end{aligned}
\label{eq:app:panoramic_gain}
\end{equation}
where $r_0$ is a fixed metric reference distance.
The squared-range factor reduces the preference for nearby surfaces
caused by their large angular footprint, while clipping bounds distant
contributions. Together with solid-angle weighting, it provides a
consistent coverage surrogate for comparing panoramic viewpoints.

\paragraph{Visibility and novelty updates.}
For Gaussian $j$, let $r_j=\|\mathbf x_j-\mathbf p\|_2$ and let
$\mathbf u_j$ be its spherical projection. We mark it visible when its
projected pixel has valid depth, $r_j$ lies in the sensing interval, and
$|r_j-D_{\mathbf p}(\mathbf u_j)|\leq\epsilon_d$.
We set $\epsilon_d=\sqrt{3}\delta$, the voxel diagonal, to match the
visibility tolerance to the spatial resolution of the proxy map.
Writing this decision as $v_j(\mathbf p)\in\{0,1\}$, each branch updates
\begin{equation}
\gamma'_j=\gamma_j\left(1-v_j(\mathbf p)\right)
\label{eq:app:novelty_update}
\end{equation}
after evaluating its gain. Setting novelty to zero removes subsequent
credit while preserving opacity and hence occlusion.
Gaussian geometry and opacity are shared and frozen within a search;
only the novelty vector is copied for each branch. Hypothetical views
never update $\mathcal S_t$ or the occupancy model's observation history.
After an executed motion, acquired depth updates the map and regenerates
the planning representation.

\subsubsection{Position-Centric Planning and Search Space Analysis}
\label{app:planning_analysis}

\paragraph{Why positions suffice.}
Let $g_t(\mathbf p,\mathbf d)$ be the directional gain density induced by
the current geometry and novelty state. For complete spherical support
and a rotationally symmetric sensing range, camera rotation only changes
the parameterization of the gain integral:
\begin{equation}
G_t(\mathbf p,\mathbf R)
=\int_{\mathbb S^2}g_t(\mathbf p,\mathbf R\mathbf q)\,\mathrm d\omega(\mathbf q)
=\int_{\mathbb S^2}g_t(\mathbf p,\mathbf d)\,\mathrm d\omega(\mathbf d)
=G_t(\mathbf p).
\label{eq:app:orientation_invariance}
\end{equation}
The equality follows from rotational invariance of spherical measure.
It motivates allocating search to spatial positions. All simulated
observations and candidate renders use the same canonical orientation,
fixing the discrete angular sampling pattern. Camera rotation is still
used when registering acquired observations.

\begin{algorithm}[t]
\caption{Position-Centric Spatial Beam Search}
\label{alg:spatial_beam_search}
\small
\begin{algorithmic}[1]
\REQUIRE Position $\mathbf p_t$, planning Gaussians, novelty
$\boldsymbol\gamma_t$, width $K$, depth $H$
\ENSURE First selected motion, or a no-motion status

\STATE $\mathcal B\leftarrow
\{(\mathbf p_t,(),0,\boldsymbol\gamma_t)\}$

\FOR{$h=1,\ldots,H$}
    \STATE $\mathcal E\leftarrow\emptyset$

    \FORALL{$(\mathbf p,\pi,U,\boldsymbol\gamma)\in\mathcal B$}
        \FORALL{$\mathbf p'\in\mathcal A_{\mathrm{valid}}(\mathbf p,h)$}
            \STATE $(\Delta G,\mathbf v)\leftarrow
            \operatorname{Evaluate}(\mathbf p',\boldsymbol\gamma)$

            \STATE $\gamma'_j\leftarrow\gamma_j(1-v_j)$ for every $j$

            \STATE Add $(\mathbf p',\pi\mathbin{\Vert}\mathbf p',
            U+\Delta G,\boldsymbol\gamma')$ to $\mathcal E$
        \ENDFOR
    \ENDFOR

    \IF{$\mathcal E=\emptyset$}
        \STATE \textbf{return} no-motion status
    \ENDIF

    \STATE $\mathcal B\leftarrow\operatorname{TopK}(\mathcal E)$
    by accumulated utility
\ENDFOR

\STATE \textbf{return} the first motion of the highest scoring path in $\mathcal B$

\end{algorithmic}
\end{algorithm}

\paragraph{Spatial actions and trajectory utility.}
We use six translations $\ell\{\pm\mathbf e_x,\pm\mathbf e_y,
\pm\mathbf e_z\}$ on a metric position lattice. A successor is rejected
if the segment leaves the prescribed flight volume or its swept vehicle
sphere intersects a voxel with $\bar\sigma_t\geq\tau_{\mathrm{occ}}$,
where $\tau_{\mathrm{occ}}\in(0,1)$ is a fixed occupancy threshold.
The executed first segment must additionally lie in observed free space;
later hypothetical segments use the frozen occupancy prediction.
Thus, long lookahead can consider unobserved regions while the next
motion is supported by acquired depth. All feasibility checks use this
map, without access to ground truth scene geometry.

Each beam node stores its trajectory, accumulated utility, and novelty
vector. For $\pi_t=(\mathbf p_{t+1},\ldots,\mathbf p_{t+H})$,
\begin{equation}
U_t(\pi_t)
=\sum_{h=1}^{H}
\widehat G_t\!\left(\mathbf p_{t+h};
\boldsymbol\gamma_t^{(h-1)}\right),
\label{eq:app:trajectory_utility}
\end{equation}
where each novelty state follows Eq.~\ref{eq:app:novelty_update}.
Paths reaching the same position remain distinct because their previous
observations can differ. Revisits are permitted, allowing a trajectory
to return through explored space to reach another region.
The translation checks are reversible, so a feasible path can always
extend by returning along its preceding edge. If the root has no valid
successor, the planner returns a no-motion status. Otherwise, beam search
retains the $K$ highest scoring paths at each depth and executes the first
motion of the best path after depth $H$. Ties follow a fixed action order.

\paragraph{Search workload.}
Let $\mathcal B_{h-1}$ denote the retained nodes before expansion $h$ and
$\mathcal A_{\mathrm{valid}}(n)$ their valid successors. Scoring every valid
successor before pruning requires
\begin{equation}
N_{\mathrm{eval}}(K,H)
=\sum_{h=1}^{H}\sum_{n\in\mathcal B_{h-1}}
|\mathcal A_{\mathrm{valid}}(n)|
\leq d\sum_{h=0}^{H-1}\min(K,d^h),
\label{eq:app:exact_workload}
\end{equation}
where $d=6$ for our spatial actions. The bound becomes exact for a regular
tree without feasibility pruning and accounts for initial beam growth.
Once the beam is filled, each additional depth requires at most $dK$
candidate evaluations.
For a matched catalogue pairing each spatial successor with
$A_{\mathrm{ori}}$ orientations, the branching factors are
$d_{\mathrm{persp}}=6A_{\mathrm{ori}}$ and $d_{\mathrm{pano}}=6$.
Removing orientation enumeration therefore makes more spatial paths or
greater depth affordable in terms of candidate evaluations.
Since panoramic rendering has its own cost, actual width and depth are
chosen using the measured latency model in
Appendix~\ref{app:latency_model}.

In Algorithm~\ref{alg:spatial_beam_search},
$\mathcal A_{\mathrm{valid}}(\mathbf p,h)$ applies the additional observed
free-space requirement when $h=1$.
$\operatorname{Evaluate}$ returns gain and visibility before any novelty
update; $\Vert$ appends a position. $\operatorname{TopK}$ retains all
entries when fewer than $K$ are available.

\subsubsection{Planning Latency Measurement and Prediction}
\label{app:latency_model}

\paragraph{Latency accounting.}
We measure planning latency from receiving a panoramic observation to
producing the next motion command. At the start of scheduling, map
integration, occupancy inference, Imagined Gaussian construction, and
scheduler input preparation have already completed. Their elapsed time
$a_t$ is measured directly. We therefore predict only the remaining
runtime:
\begin{equation}
\widehat\tau_{t,m}^{\mathrm{plan}}
=a_t+\widehat r_\psi(\mathbf w_t,K_m,H_m),
\label{eq:app:latency_predictor}
\end{equation}
where $\{(K_m,H_m)\}_{m=1}^{M}$ is the catalogue of supported search
configurations. The remaining runtime includes spatial encoding,
latency prediction, configuration selection, beam search, and command
preparation. This decomposition uses the time already spent to determine
how much computation remains affordable. Physical flight and image
capture time are outside this interval. For Figure~\ref{fig:DBS_ablation}, we report the measured
preprocessing time $a_t$ and split the remaining runtime into
configuration selection and search with command output.
Configuration selection includes spatial encoding, latency prediction,
and search-configuration selection.

\paragraph{Latency predictor.}
The descriptor $\mathbf w_t$ contains the numbers of observed and imagined
Gaussians used for planning, mean predicted occupancy, and the observed
voxel fraction in the scheduler grid. These statistics are available
before search. A separate MLP takes normalized $\mathbf w_t$, $K$, and $H$
as inputs and uses two hidden layers with ReLU activations and a softplus
output to predict a nonnegative runtime. Keeping $K$ and $H$ as separate
inputs captures differences between wide and deep searches with the same
product $KH$.

We fit the predictor using repeated measurements from restored mapping
states after warm-up. Profiling executes the full scheduling computation
and forces each catalogue configuration in turn. Wall-clock measurements
synchronize GPU work at the timing boundaries. To account for runtime
variation, we predict an upper conditional quantile using the pinball loss:
\begin{equation}
\begin{aligned}
\mathcal L_{\mathrm{lat}}(\psi)
&=\mathbb E_{(\mathbf w,K,H,r)\sim\mathcal D_{\mathrm{lat}}}
\left[\rho_\alpha\!\left(r-\widehat r_\psi(\mathbf w,K,H)\right)\right],\\
\rho_\alpha(u)&=\max\{\alpha u,(\alpha-1)u\},
\end{aligned}
\label{eq:app:latency_loss}
\end{equation}
where $r$ is the measured remaining runtime and $\alpha\in(1/2,1)$ specifies
the chosen upper quantile. Feature normalization is fixed using the
profiling data. The predictor shares no trainable parameters with the
scheduler.

\paragraph{Budget admission.}
For a prescribed planning budget $b_t^\tau$, the admissible configuration
indices are
\begin{equation}
\mathcal F_t(b_t^\tau)
=\left\{m\in\{1,\ldots,M\}:
a_t+\widehat r_\psi(\mathbf w_t,K_m,H_m)\leq b_t^\tau\right\}.
\label{eq:app:feasible_set}
\end{equation}
The scheduler selects only from this set. If it is empty, we execute the
configuration with the smallest predicted runtime and record the decision
as having no admissible configuration. Quantile prediction provides an
empirical allowance for runtime variation; actual budget violations are
measured separately and no hard deadline guarantee is assumed.

\subsubsection{Dynamic Beam Search Scheduler and Offline Training}
\label{app:scheduler_training}

\paragraph{Spatial encoding and configuration selection.}
The scheduler learns how local geometry and exploration progress affect
the value of search width and depth. From predicted occupancy
$\widehat\sigma_t$ and registered observations $\mathcal S_t$, we construct
a coarse voxel grid $\mathbf X_t$ centered at the current position
$\mathbf p_t$ and aligned with the world axes. Its fixed metric extent
covers the maximum supported planning range and the associated observation
region. Three channels encode predicted occupancy, observed occupied
space, and observed free space. The latter two are accumulated from depth
rays, distinguishing unexplored regions from confirmed empty space.

A spatial encoder $E_\theta$ uses three 3D convolution blocks with ReLU
activations and spatial downsampling. Adaptive average pooling to a coarse
spatial grid followed by flattening retains the arrangement of nearby
structures. An MLP $h_\phi$ with two hidden ReLU layers combines this
representation with the remaining budget and outputs one logit per
configuration:
\begin{equation}
\begin{aligned}
\mathbf X_t
&=\operatorname{Voxelize}(\widehat\sigma_t,\mathcal S_t,\mathbf p_t),
\qquad \mathbf z_t=E_\theta(\mathbf X_t),\\
\beta_t&=\frac{b_t^\tau-a_t}{b_{\mathrm{ref}}},
\qquad \mathbf s_t=h_\phi([\mathbf z_t;\beta_t])\in\mathbb R^M,
\end{aligned}
\label{eq:app:scheduler_state}
\end{equation}
where $b_{\mathrm{ref}}>0$ is a fixed time scale. For a nonempty
$\mathcal F_t=\mathcal F_t(b_t^\tau)$, the masked distribution is
\begin{equation}
p_{t,m}
=\frac{\exp(s_{t,m})}{\sum_{j\in\mathcal F_t}\exp(s_{t,j})},
\qquad m\in\mathcal F_t,
\label{eq:app:masked_scheduler}
\end{equation}
with zero probability outside $\mathcal F_t$. Online execution selects
$m_t=\operatorname*{arg\,max}_{m\in\mathcal F_t}p_{t,m}$, runs beam search
once with $(K_{m_t},H_{m_t})$, and executes its first motion. The
configuration is selected again after the next observation. A fixed
catalogue order resolves ties throughout.

\begin{algorithm}[t]
\caption{Offline Training of the Dynamic Beam Search Scheduler}
\label{alg:scheduler_training}
\small
\begin{algorithmic}[1]
\REQUIRE Mapping states, configuration catalogue, fitted latency predictor,
budgets, window $L$, temperature $T$
\ENSURE Encoder and scheduler parameters $(\theta,\phi)$

\STATE Initialize training set $\mathcal D\leftarrow\emptyset$

\FORALL{state and budget pairs $(i,b)$}
    \STATE Form $\mathcal F_i(b)$ using the recorded preprocessing time $a_i$

    \IF{$\mathcal F_i(b)\ne\emptyset$}
        \FORALL{$m\in\mathcal F_i(b)$}
            \STATE Restore state $i$ and execute one motion using configuration $m$
            \STATE Execute $L-1$ further motions using the reference policy at budget $b$
            \STATE Compute $J_i(m;b)$ using Eq.~\ref{eq:app:oracle_utility}
        \ENDFOR

        \STATE Construct $q_i(\cdot;b)$ and store the training example in $\mathcal D$
    \ENDIF
\ENDFOR

\STATE Optimize $(\theta,\phi)$ using Eq.~\ref{eq:app:scheduler_loss}

\end{algorithmic}
\end{algorithm}

\paragraph{Rollout supervision.}
We collect mapping states from training scenes using several fixed search
configurations at different exploration stages. For each state $i$ and
sampled budget $b$, every admissible configuration is evaluated from the
same pose, observed map, and model state. Configuration $m$ is used for the
first planning decision, and only its first selected motion is executed.
The remaining $L-1$ motions follow a common reference policy under the same
budget $b$. At each subsequent decision, this policy updates the map,
recomputes admission, and selects the admissible configuration with the
largest predicted runtime, using the same fallback when necessary. This
rule uses the available planning budget and provides a consistent
continuation for evaluating the initial choice.

Let $C_i\in[0,1]$ be initial surface coverage and
$C_{i,\ell}^{m,b}$ the coverage after $\ell$ executed motions under this
protocol. We assign the utility
\begin{equation}
J_i(m;b)
=\sum_{\ell=1}^{L}\left[C_{i,\ell}^{m,b}-C_i\right].
\label{eq:app:oracle_utility}
\end{equation}
The common window $L$ is independent of search depth $H$, so deeper
searches receive no advantage from being evaluated over more motions.
Accumulating coverage improvements also rewards gains obtained earlier
in the window. Ground truth surfaces are used only to measure coverage,
never as scheduler inputs or for candidate scoring. The resulting labels
evaluate the current configuration under a shared continuation policy;
they depend on $b$ because later admission decisions also use this budget.

\paragraph{Training objective.}
For $\mathcal F_i(b)\ne\emptyset$, rollout utilities define soft targets
over admissible configurations:
\begin{equation}
q_i(m;b)
=\frac{\exp(J_i(m;b)/T)}
{\sum_{j\in\mathcal F_i(b)}\exp(J_i(j;b)/T)},
\qquad m\in\mathcal F_i(b),
\label{eq:app:oracle_distribution}
\end{equation}
where $T>0$ controls target concentration. Soft targets retain alternatives
with similar coverage utility. The encoder and selection head are trained
jointly with masked cross entropy:
\begin{equation}
\mathcal L_{\mathrm{sched}}(\theta,\phi)
=-\mathbb E_{(i,b)\sim\mathcal D}
\left[\sum_{m\in\mathcal F_i(b)}
q_i(m;b)\log p_{i,m}(b)\right],
\label{eq:app:scheduler_loss}
\end{equation}
where $p_{i,m}(b)$ is the scheduler probability at state $i$ under budget
$b$. The occupancy predictor and fitted latency predictor remain frozen.
The loss learns the relative coverage utility of configurations
admitted by the runtime model. Runtime prediction determines
admission, while rollout supervision evaluates coverage over a
common motion window. Exploration time is evaluated separately
in the efficiency study.

\subsection{Experiment}
\label{app:experiment}

\begin{figure}[htbp]
    \centering
    \includegraphics[width=\textwidth]{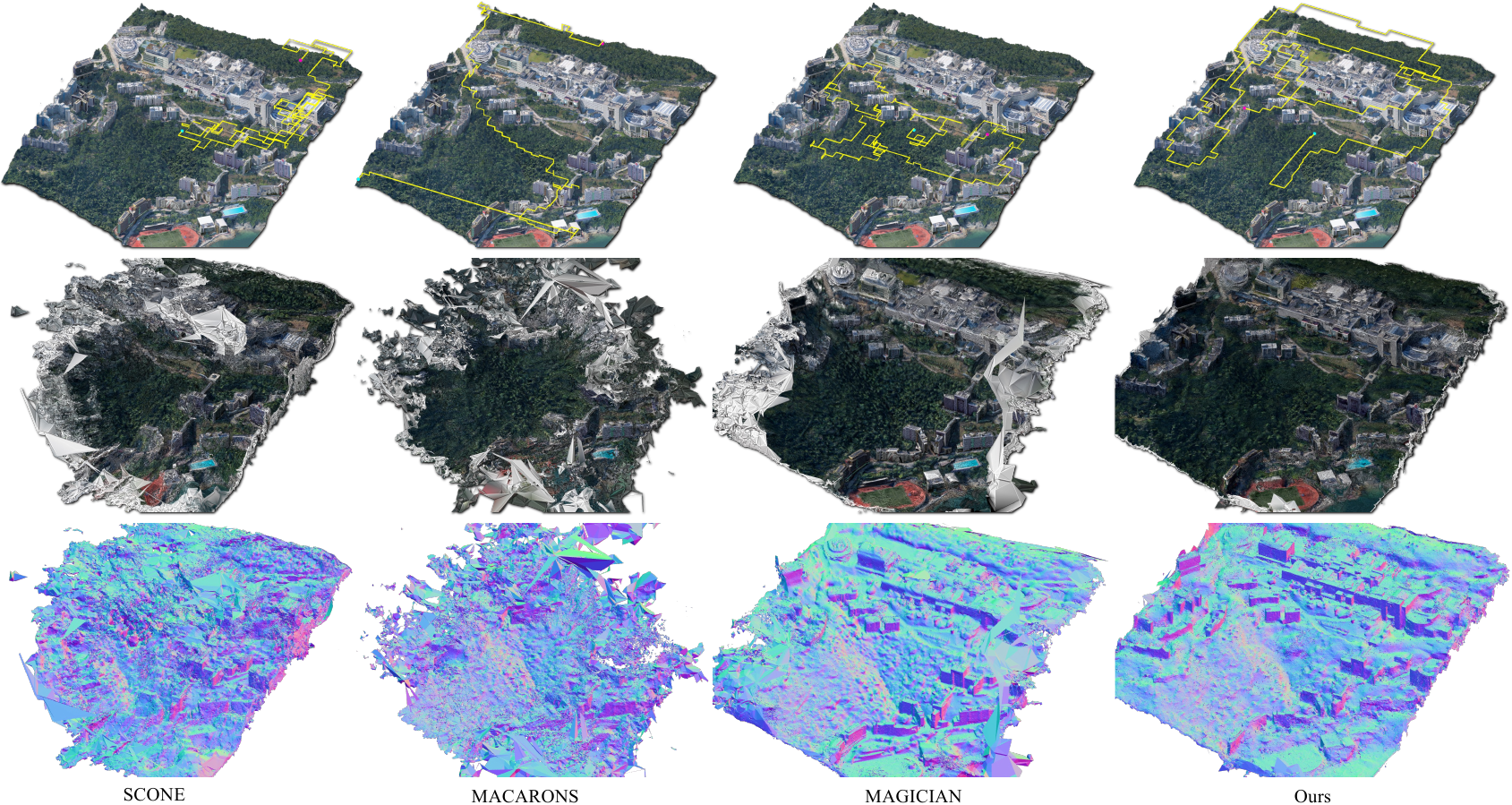}
    \caption{\textbf{Qualitative comparison on HKUST.}
    From top to bottom: exploration trajectories, textured MILo
    reconstructions, and surface normal maps.
    PIONEER achieves broader spatial coverage and preserves more
    complete building geometry with fewer visible artifacts.}
    \label{fig:qualitative_reconstruction_HKUST}
\end{figure}

\begin{figure}[htbp]
    \centering
    \includegraphics[width=\textwidth]{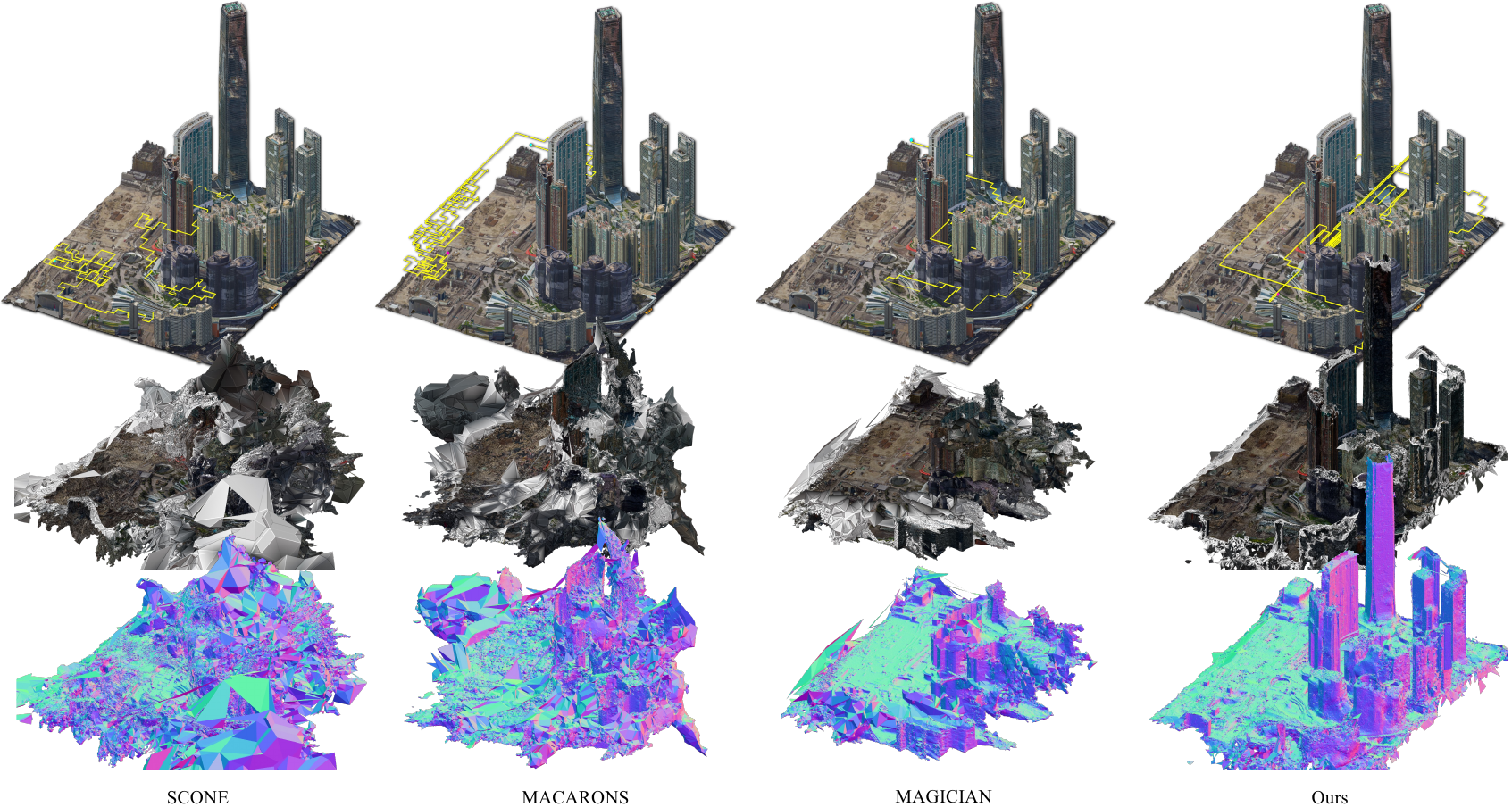}
    \caption{\textbf{Qualitative comparison on ICC.}
    From top to bottom: exploration trajectories, textured MILo
    reconstructions, and surface normal maps.
    PIONEER reconstructs the high-rise buildings more completely,
    particularly their vertical structures.}
    \label{fig:qualitative_reconstruction_ICC}
\end{figure}

\begin{figure}[htbp]
    \centering
    \includegraphics[width=\textwidth]{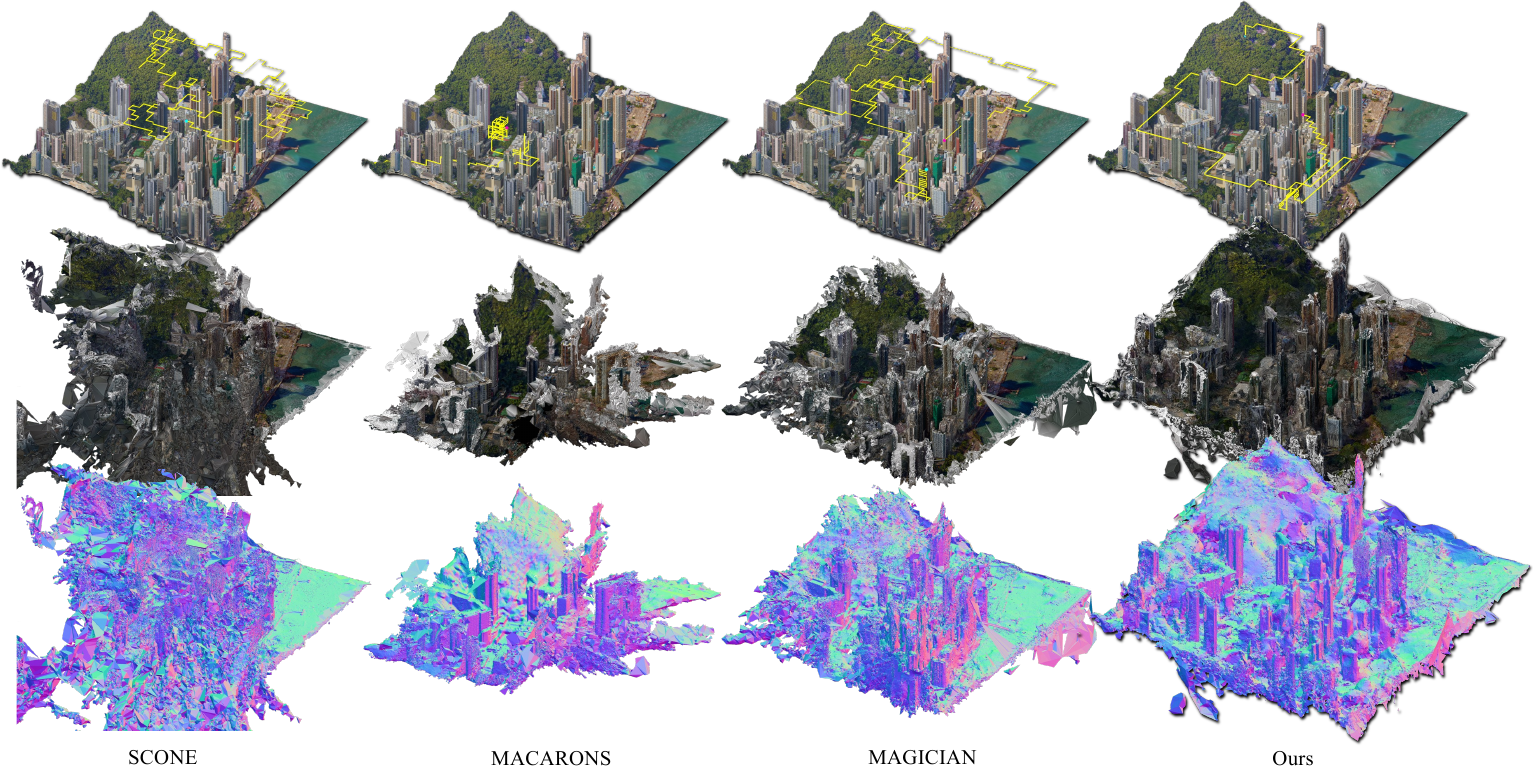}
    \caption{\textbf{Qualitative comparison on Kennedy Town.}
    From top to bottom: exploration trajectories, textured MILo
    reconstructions, and surface normal maps.
    PIONEER reconstructs the dense urban buildings more completely.}
    \label{fig:qualitative_reconstruction_KT}
\end{figure}

\begin{figure}[htbp]
    \centering
    \includegraphics[width=\textwidth]{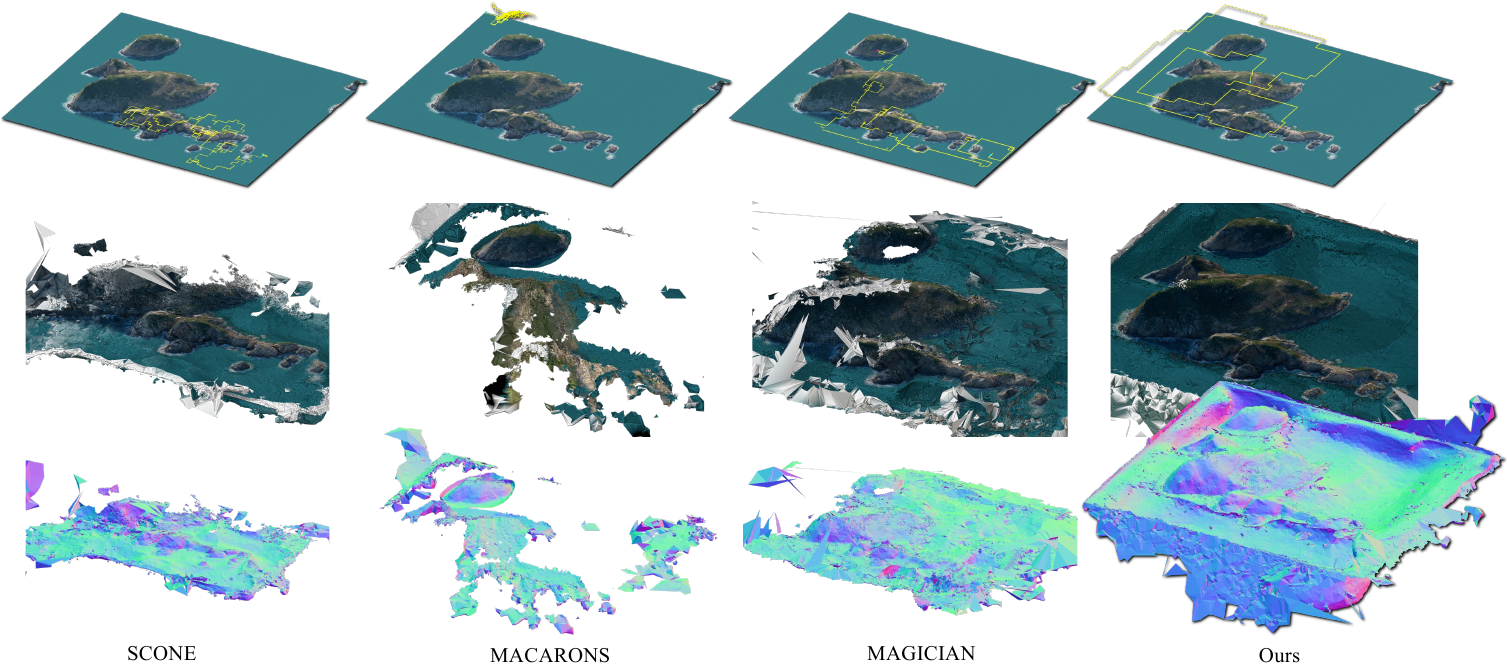}
    \caption{\textbf{Qualitative comparison on Ninepin Group.}
    From top to bottom: exploration trajectories, textured MILo
    reconstructions, and surface normal maps.
    PIONEER achieves more complete reconstruction of the major
    islands and coastlines, with fewer missing regions.}
    \label{fig:qualitative_reconstruction_Island}
\end{figure}

We provide additional qualitative comparisons with SCONE, MACARONS,
and MAGICIAN on HKUST, ICC, Kennedy Town, and Ninepin Group.
These comparisons follow the same scene-specific exploration time
budgets as the main experiments. For each method, MILo~\citep{guedon2025milo}
reconstructs the scene using only images acquired within the
corresponding time budget.
HKUST, Kennedy Town, and ICC each span
$750\,\mathrm{m}\times600\,\mathrm{m}$, while Ninepin Group spans
$1200\,\mathrm{m}\times1000\,\mathrm{m}$.
Figures~\ref{fig:qualitative_reconstruction_HKUST},
\ref{fig:qualitative_reconstruction_ICC},
\ref{fig:qualitative_reconstruction_KT},
and~\ref{fig:qualitative_reconstruction_Island}
show the exploration trajectories, textured reconstructions,
and corresponding surface-normal renderings, illustrating how
the observations collected within the available time affect
reconstruction completeness and structural quality.

\paragraph{Motivation and system design.}
PIONEER addresses efficient active mapping of large-scale environments
under limited exploration time.
Our approach jointly considers how observations are acquired and
how future observation locations are selected.
Panoramic sensing captures all viewing directions at each location,
reducing the need to enumerate camera orientations and allowing
planning to focus on spatial viewpoint sequences.
PIONEER combines this observation model with occupancy-guided
multi-step planning and budget-aware allocation of search computation.
The broader angular coverage of panoramic observations is an
intended advantage of this design and forms part of our contribution.
Our experiments therefore assess how these components work together
to improve mapping efficiency in large-scale scenes.

\paragraph{Evaluation rationale.}
Table~\ref{tab:main_results} compares methods with their original sensing configurations
under matched computation budgets.
Table~\ref{tab:pano_results} additionally matches the panoramic
observation configuration across methods.
Both comparisons use the same per-run computing resources and
evaluate only observations acquired within the respective budgets.

\paragraph{Time budgets.}
For the comparisons under fixed time budgets, we allocate total
computation times of $6{,}500\,\mathrm{s}$, $10{,}000\,\mathrm{s}$,
$12{,}000\,\mathrm{s}$, and $12{,}000\,\mathrm{s}$ to HKUST, ICC,
Ninepin Group, and Kennedy Town, respectively.
All methods and starting positions share the same budget within
each scene. Coverage and reconstruction are evaluated using only observations
acquired within the corresponding budget.
The supplementary coverage-progression analysis uses a fixed
budget of 300 observation locations. This analysis
characterizes how coverage accumulates with successive observations
and whether its growth slows as exploration proceeds.
Together, the two protocols assess mapping quality within a common
time budget and coverage development over a fixed number of
observation locations.

\paragraph{Reconstruction settings.}
The original scene meshes contain approximately $10^7$ faces,
together with high-resolution textures.
Our experiments are conducted on an NVIDIA RTX 3090 GPU with
$24\,\mathrm{GB}$ of memory.
To accommodate MILo reconstruction within this memory budget,
we simplify the meshes to approximately $10^6$ faces and reduce
the texture-atlas configuration from $32\times32$ to $8\times8$
for the reconstruction results presented here.
These reduced settings limit visual sharpness and the recovery
of fine geometric and texture details.
The resulting reconstructions serve as a complementary qualitative
assessment of exploration coverage, with our comparison focusing
on scene completeness and the recovery of major structures.
The dataset retains the original full-resolution meshes and textures,
supporting reconstruction evaluation at higher fidelity when
sufficient GPU memory is available.

It can be observed that, PIONEER produces more complete and coherent reconstructions across
all four scenes. On HKUST, it better preserves campus buildings
and surrounding terrain, with fewer large spurious mesh structures.
On ICC, it recovers the dominant high-rise buildings and their
vertical extent more completely, whereas the baselines exhibit
missing upper structures and substantial geometric artifacts.
On Ninepin Island, PIONEER reconstructs the major islands and their
coastlines more completely, while the baseline reconstructions
contain large missing regions or fragmented surfaces.
The surface-normal renderings further illustrate these differences
in geometric completeness and structural coherence.
These improvements are consistent with the combination of panoramic
angular coverage and occupancy-guided long-horizon planning:
the former captures observations across viewing directions at each
position, while the latter guides exploration toward informative
regions beyond the current observations.
Together, they enable more effective data acquisition for downstream
reconstruction under the same number of exploration steps and
total travel distance.

\begin{figure}[htbp]
    \centering
    \includegraphics[width=\textwidth]{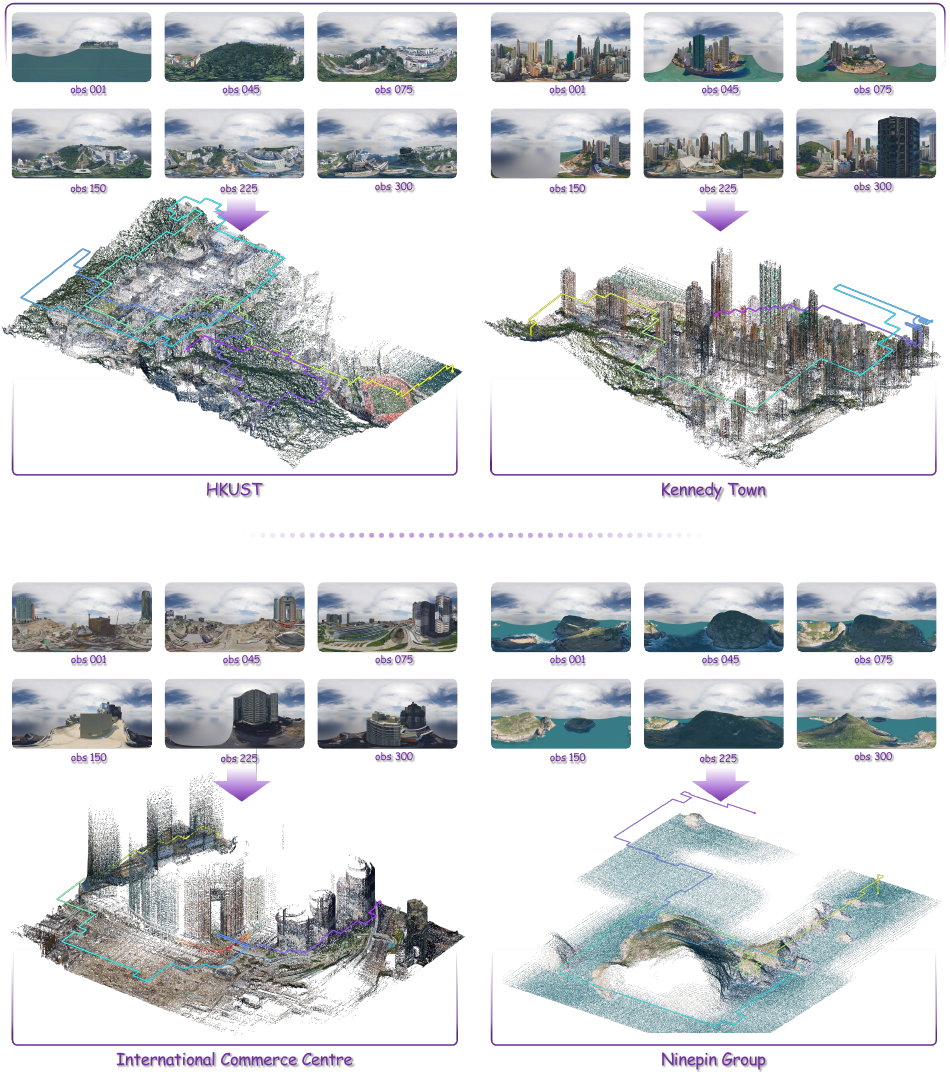}
    \caption{
        \textbf{Qualitative exploration results across four scenes.}
        For each scene, we show PIONEER's executed trajectory,
        panoramic observations captured at steps 1, 45, 75, 150,
        225, and 300, and the accumulated point cloud after
        300 exploration steps.
    }
    \label{fig:app_trajectories}
\end{figure}

\paragraph{Exploration trajectories and scene-dependent coverage.}
Figure~\ref{fig:app_trajectories} presents PIONEER's exploration
trajectories in four scenes, panoramic observations captured at
steps 1, 45, 75, 150, 225, and 300, and the accumulated point clouds
after 300 exploration steps.
These examples span campus buildings and hillside terrain at HKUST,
dense urban structures in Kennedy Town, high-rise buildings and
open surrounding areas at the ICC,
and island terrain in the Ninepin Group.
The observations illustrate how translation provides complementary
views of scene surfaces despite the full angular coverage available
at each position.

After 300 observation locations, the remaining unobserved regions
in ICC are consistent with mutual occlusion among closely spaced
high-rise buildings. Foreground structures restrict visibility
of recessed facades, lower building surfaces, and spaces between
buildings, requiring observations from additional positions.
Panoramic sensing captures all viewing directions at each position,
but cannot reveal surfaces behind intervening structures.
Successive observations may therefore overlap substantially while
adding relatively little new coverage. From an occupancy perspective,
the spatial arrangement of occupied regions determines both the
potential value of a candidate position and the visibility of
surrounding surfaces. Occupancy predictions guide exploration toward
potentially informative regions, while only directly observed
surfaces contribute to measured coverage.

The more open areas in HKUST and the exposed terrain in the
Ninepin Group offer broader lines of sight, allowing observations
to capture more spatially distributed surfaces. Terrain
self-occlusion nevertheless requires complementary viewpoints
around hills and cliffs. These qualitative results illustrate
how scene geometry, visibility, and viewpoint accessibility
shape coverage accumulation over 300 observation locations.

\begin{figure}[p]
    \centering
    \includegraphics[
        width=\linewidth,
        height=0.82\textheight,
        keepaspectratio
    ]{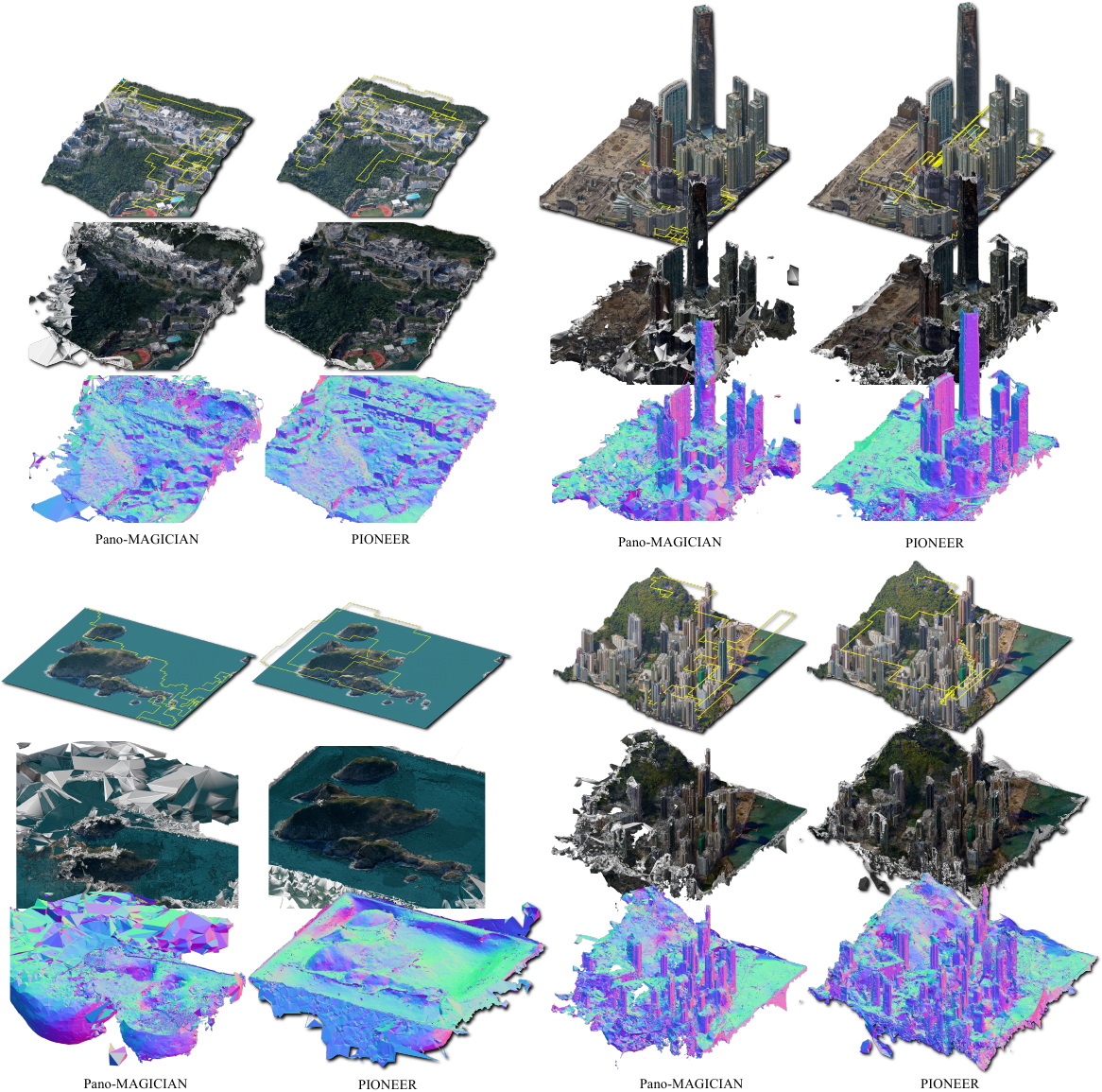}
    \caption{
    Qualitative comparison with panoramic observations.
    Pano-MAGICIAN and PIONEER are compared on HKUST (top left),
    ICC (top right), Ninepin Group (bottom left), and
    Kennedy Town (bottom right).
    Each scene shows exploration trajectories, textured MILo
    reconstructions, and surface-normal maps from top to bottom.
    Reconstructions use observations acquired within the matched
    computation budget.
    }
    \label{fig:pano_reconstruction}
\end{figure}

\paragraph{Panoramic reconstruction comparison.}
Figure~\ref{fig:pano_reconstruction} shows broader spatial
exploration and more complete reconstructed surfaces with PIONEER.
The urban examples retain more continuous building and ground
regions, while the Ninepin Group example contains fewer large
spurious planar facets.
These differences remain visible when both methods use
panoramic observations.

\begin{figure}[htbp]
    \centering
    \includegraphics[width=\textwidth]{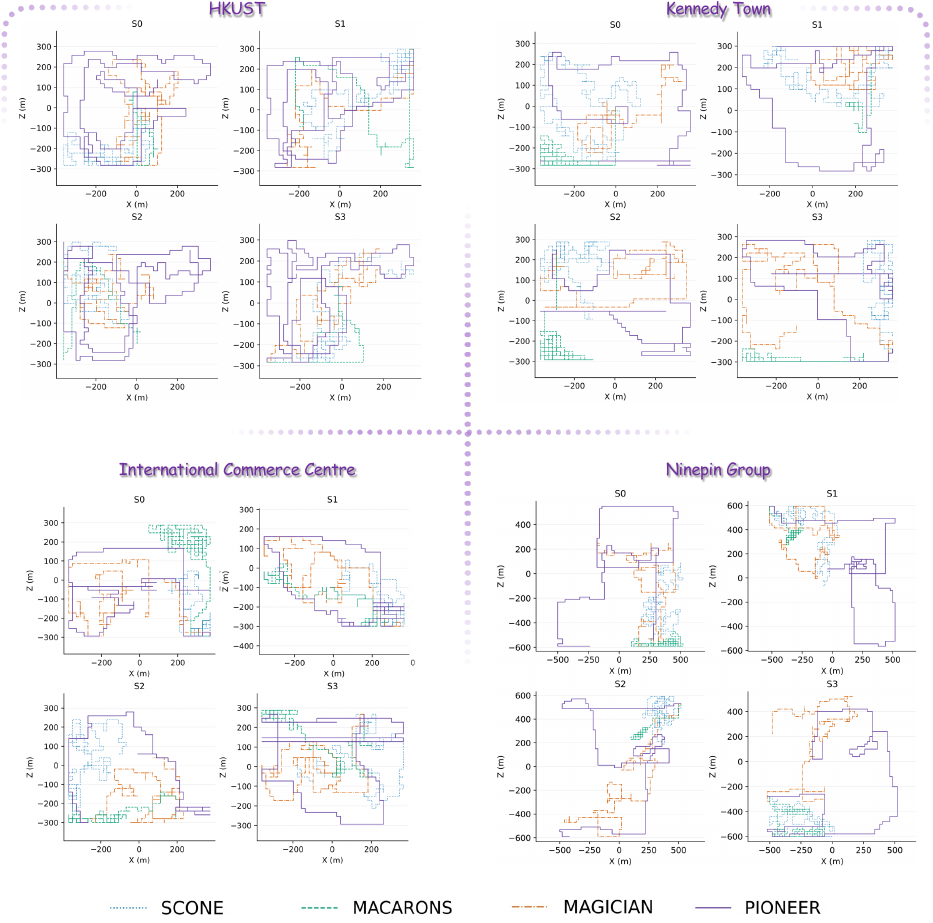}
    \caption{\textbf{Exploration trajectories across four scenes.}
    Horizontal projections are shown for four initial positions
    (S0--S3) per scene. Colors and line styles distinguish methods;
    both axes are expressed in meters.}
    \label{fig:app:path_comparison}
\end{figure}

\paragraph{Exploration Trajectories.}
Figure~\ref{fig:app:path_comparison} compares the horizontal
projections of exploration trajectories from four initial
positions (S0--S3) in each scene.
PIONEER generally traverses a broader spatial extent, whereas
SCONE and MACARONS often produce more concentrated projected
trajectories.
This difference is particularly visible in Ninepin Group,
where PIONEER connects widely separated regions while the
trajectories of these two baselines remain largely localized.
MAGICIAN also exhibits substantial spatial exploration in
several runs, although its trajectories vary considerably
with the initial position.
Together with the coverage results, these trajectories show that
PIONEER acquires observations across more spatially distributed
regions in the displayed runs.
Together with the coverage results below, these trajectories
suggest that the search effectively directs observations
toward additional scene regions.
Since altitude is omitted, intersections in these projections
do not necessarily indicate repeated visits to the same
3D position.

\begin{figure}[htbp]
    \centering
    \includegraphics[width=\textwidth]{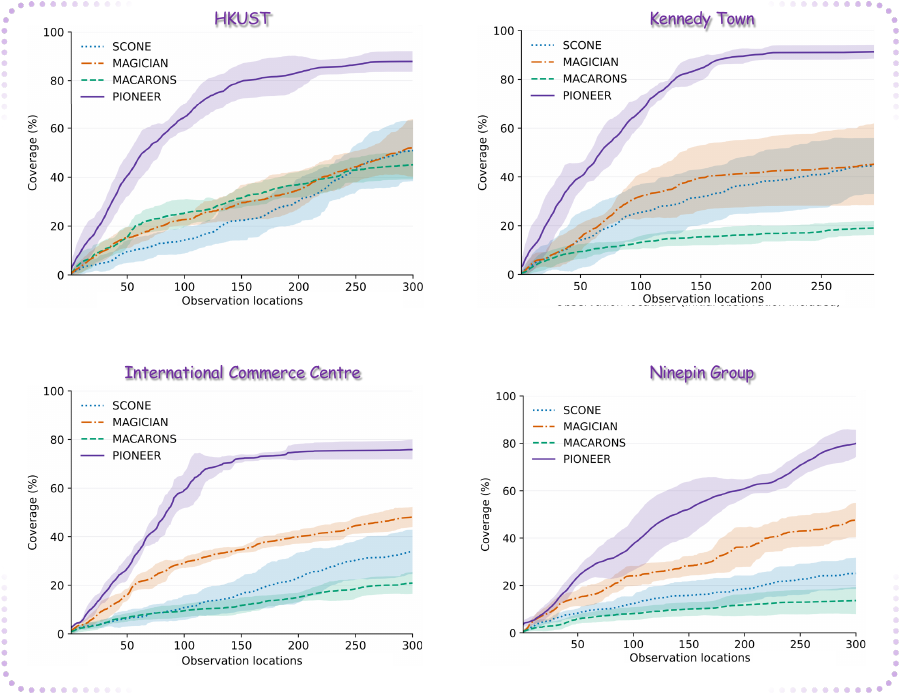}
    \caption{\textbf{Surface coverage during exploration.}
    Coverage is plotted against the number of observation
    locations for PIONEER and three baselines across four scenes.}
    \label{fig:app:coverage_progression}
\end{figure}

\paragraph{Coverage Progression.}
Figure~\ref{fig:app:coverage_progression} plots coverage against the number of observation locations
for runs extending to 300 locations. PIONEER maintains higher
coverage over most of the plotted range. Coverage growth slows in
the later stages on HKUST, Kennedy Town, and ICC, whereas Ninepin
Group continues to gain coverage near the end of the evaluated
range. These results characterize coverage accumulation and
saturation trends under a fixed observation-location budget.

\end{document}